%% file: main.tex
\documentclass[10pt,twocolumn,letterpaper]{article}

\providecommand*{\papermode}{arxiv}

\newif\ifanonymous \newif\ifkeepsuppl
\def\modeReview{review}\def\modeArxiv{arxiv}\def\modeCameraReady{cameraready}
\ifx\papermode\modeReview
  \anonymoustrue \keepsupplfalse
  \usepackage[review]{cvpr}
\else\ifx\papermode\modeArxiv
  \anonymousfalse \keepsuppltrue
  \usepackage[pagenumbers]{cvpr}
\else\ifx\papermode\modeCameraReady
  \anonymousfalse \keepsupplfalse
  \usepackage{cvpr}
\else
  \errmessage{Unknown paper mode: use review, arxiv, or cameraready}
\fi\fi\fi

\input{preamble}

\definecolor{cvprblue}{rgb}{0.21,0.49,0.74}
\definecolor{aipink}{HTML}{F0529C}
\usepackage[pagebackref,breaklinks,colorlinks,allcolors=cvprblue]{hyperref}

\def\confName{CVPR}
\def\confYear{2027}

\title{RobotDLSS: Sim-to-Real Rendering from Reference Images}

\ifanonymous
\author{Anonymous CVPR submission}
\else
\newcommand{\authorsep}{\hspace{1.4em}}
\newcommand{\affilsep}{\hspace{1.8em}}
\author{\mbox{}\\[-2.3em]
Xinyu Zhang\textsuperscript{1}\authorsep Tobias J\"ulg\textsuperscript{2}\authorsep Naman Shah\textsuperscript{1}\authorsep Max Argus\textsuperscript{1}\authorsep Jason Lee\textsuperscript{3}\\[0.1em]
Winson Han\textsuperscript{1}\authorsep Sumeet Batra\textsuperscript{1}\authorsep Rohun Tripathi\textsuperscript{1}\authorsep Jiafei Duan\textsuperscript{4}\authorsep Dieter Fox\textsuperscript{1}\\[0.45em]
{\small \textsuperscript{1}Allen Institute for AI\affilsep \textsuperscript{2}University of Technology Nuremberg\affilsep \textsuperscript{3}Stanford University\affilsep \textsuperscript{4}National University of Singapore}\\[0.1em]
{\small Project page: \href{https://allenai.github.io/RobotDLSS}{\textcolor{aipink}{\texttt{https://allenai.github.io/RobotDLSS}}}}\\[-2.6em]
}
\fi

\begin{document}
\maketitle
\input{fig/teaser}
\input{sec/0_abstract}    
\input{sec/1_intro}
\input{sec/2_related_work}
\input{sec/3_method}
\input{sec/4_experiment}

\input{sec/5_conclusion}

\clearpage
\input{sec/6_llmstatement}

{
    \small

\input{mainbbl.bbl}
}

\ifkeepsuppl\else
\hypersetup{bookmarksdepth=-2}
\backrefsetup{disable}
\fi
\input{sec/X_suppl}

\end{document}

%% file: preamble.tex
\usepackage{cuted} 

\usepackage{currfile} 

\usepackage{caption} 
\usepackage{multirow,makecell,array}
\usepackage{colortbl}        
\usepackage{pifont}          
\usepackage{multicol}        
\usepackage{pgfplots}        
\pgfplotsset{compat=1.18}
\usepgfplotslibrary{groupplots}
\usetikzlibrary{calc}
\providecommand{\eg}{e.g.\@\xspace}

\AtEndPreamble{\crefname{figure}{Fig.}{Figs.}}
\AtEndPreamble{%
  \crefname{appendix}{Appendix}{Appendices}\Crefname{appendix}{Appendix}{Appendices}%
  \crefname{subappendix}{Appendix}{Appendices}\Crefname{subappendix}{Appendix}{Appendices}%
  \crefname{subsubappendix}{Appendix}{Appendices}\Crefname{subsubappendix}{Appendix}{Appendices}}

\definecolor{oursbg}{RGB}{229,238,250}
\definecolor{cyes}{RGB}{30,130,60}
\definecolor{cno}{RGB}{185,60,50}
\definecolor{cpart}{RGB}{200,130,20}
\definecolor{cgoogle}{RGB}{52,101,164}
\definecolor{cwidowx}{RGB}{206,120,20}
\definecolor{cgrid}{RGB}{215,215,215}
\definecolor{cvm}{RGB}{120,120,120}
\definecolor{cours}{RGB}{40,90,170}

\newcommand{\cmark}{\textcolor{cyes}{\ding{51}}}
\newcommand{\xmark}{\textcolor{black!32}{\ding{55}}}

\definecolor{famimg}{RGB}{125,135,155}
\definecolor{famvid}{RGB}{150,105,190}
\definecolor{famnr}{RGB}{45,150,170}

\definecolor{catimg}{RGB}{236,236,236}
\definecolor{catvid}{RGB}{224,241,224}
\definecolor{catnr}{RGB}{252,238,210}
\newcommand{\catbox}[1]{{\setlength{\fboxsep}{0pt}\setlength{\fboxrule}{0.3pt}\fcolorbox{black!40}{#1}{\rule{0pt}{0.7em}\rule{1.0em}{0pt}}}}
\definecolor{rk1}{RGB}{186,224,186}\definecolor{rk2}{RGB}{214,238,214}\definecolor{rk3}{RGB}{236,247,236}
\newcommand{\rkone}[1]{\textbf{#1}}
\newcommand{\rktwo}[1]{\underline{#1}}

\newcommand{\fpsc}[1]{\textcolor{\csname n@fpsT#1C\endcsname}{\nv{fpsT#1}}}

\makeatletter
\newcommand{\nv}[1]{\@ifundefined{n@#1}{\textbf{\textcolor{red}{??#1}}}{\csname n@#1\endcsname}}
\makeatother
\newcommand{\nvx}[1]{\csname n@#1\endcsname}  
\input{tab/numbers}



\definecolor{figyellow}{RGB}{246,239,200}
\definecolor{figred}{RGB}{245,190,182}

\definecolor{figyellowdark}{RGB}{165,142,13}   
\definecolor{figyellowtext}{RGB}{138,119,15}   
\definecolor{figdarkred}{RGB}{184,58,43}      

%% file: tab/numbers.tex
\expandafter\def\csname n@ablColorNote\endcsname{\catbox{cno!20}~red shade: clearly worse, by more than 3$\times$ the noise floor of \cref{tab:abl_train} (or of its 95\% interval, if wider; $R_\mathrm{warp}$: by more than 0.1); darker = larger}
\expandafter\def\csname n@ablNoiseX\endcsname{3}
\expandafter\def\csname n@ablS0Fid120\endcsname{114.2}
\expandafter\def\csname n@ablS0GripLpips\endcsname{41.63}
\expandafter\def\csname n@ablS0GripPsnr\endcsname{16.29}
\expandafter\def\csname n@ablS0InstAxvFollow\endcsname{89.0}
\expandafter\def\csname n@ablS0InstBxvSwap\endcsname{81.2}
\expandafter\def\csname n@ablS0RealLpips\endcsname{23.76}
\expandafter\def\csname n@ablS0RealPsnr\endcsname{19.52}
\expandafter\def\csname n@ablS0SimLpips\endcsname{10.45}
\expandafter\def\csname n@ablS0SimPsnr\endcsname{25.04}
\expandafter\def\csname n@ablS0XvHid\endcsname{21.33}
\expandafter\def\csname n@ablS0XvVis\endcsname{22.53}
\expandafter\def\csname n@ablS1Fid120\endcsname{+0.4}
\expandafter\def\csname n@ablS1GripLpips\endcsname{+1.94}
\expandafter\def\csname n@ablS1GripPsnr\endcsname{-0.37}
\expandafter\def\csname n@ablS1InstAxvFollow\endcsname{-24.0}
\expandafter\def\csname n@ablS1InstBxvSwap\endcsname{-22.0}
\expandafter\def\csname n@ablS1RealLpips\endcsname{+0.85}
\expandafter\def\csname n@ablS1RealPsnr\endcsname{+0.29}
\expandafter\def\csname n@ablS1SimLpips\endcsname{+0.15}
\expandafter\def\csname n@ablS1SimPsnr\endcsname{+0.05}
\expandafter\def\csname n@ablS1XvHid\endcsname{-0.07}
\expandafter\def\csname n@ablS1XvVis\endcsname{-0.17}
\expandafter\def\csname n@ablS2Fid120\endcsname{+6.9}
\expandafter\def\csname n@ablS2GripLpips\endcsname{+0.71}
\expandafter\def\csname n@ablS2GripPsnr\endcsname{-0.32}
\expandafter\def\csname n@ablS2InstAxvFollow\endcsname{-0.1}
\expandafter\def\csname n@ablS2InstBxvSwap\endcsname{-1.2}
\expandafter\def\csname n@ablS2RealLpips\endcsname{+0.93}
\expandafter\def\csname n@ablS2RealPsnr\endcsname{+0.10}
\expandafter\def\csname n@ablS2SimLpips\endcsname{+0.98}
\expandafter\def\csname n@ablS2SimPsnr\endcsname{-0.26}
\expandafter\def\csname n@ablS2XvHid\endcsname{-0.11}
\expandafter\def\csname n@ablS2XvVis\endcsname{-0.08}
\expandafter\def\csname n@ablS3Fid120\endcsname{-0.2}
\expandafter\def\csname n@ablS3GripLpips\endcsname{+2.25}
\expandafter\def\csname n@ablS3GripPsnr\endcsname{-0.28}
\expandafter\def\csname n@ablS3InstAxvFollow\endcsname{-38.8}
\expandafter\def\csname n@ablS3InstBxvSwap\endcsname{-47.6}
\expandafter\def\csname n@ablS3RealLpips\endcsname{+2.81}
\expandafter\def\csname n@ablS3RealPsnr\endcsname{-2.44}
\expandafter\def\csname n@ablS3SimLpips\endcsname{+12.41}
\expandafter\def\csname n@ablS3SimPsnr\endcsname{-6.64}
\expandafter\def\csname n@ablS3XvHid\endcsname{-6.92}
\expandafter\def\csname n@ablS3XvVis\endcsname{-7.66}
\expandafter\def\csname n@ablS4Fid120\endcsname{+5.8}
\expandafter\def\csname n@ablS4GripLpips\endcsname{+1.98}
\expandafter\def\csname n@ablS4GripPsnr\endcsname{-0.38}
\expandafter\def\csname n@ablS4InstAxvFollow\endcsname{-3.3}
\expandafter\def\csname n@ablS4InstBxvSwap\endcsname{-9.4}
\expandafter\def\csname n@ablS4RealLpips\endcsname{+0.84}
\expandafter\def\csname n@ablS4RealPsnr\endcsname{+0.04}
\expandafter\def\csname n@ablS4SimLpips\endcsname{+0.20}
\expandafter\def\csname n@ablS4SimPsnr\endcsname{-0.08}
\expandafter\def\csname n@ablS4XvHid\endcsname{+0.02}
\expandafter\def\csname n@ablS4XvVis\endcsname{-0.15}
\expandafter\def\csname n@ablS5Fid120\endcsname{+4.6}
\expandafter\def\csname n@ablS5GripLpips\endcsname{+0.71}
\expandafter\def\csname n@ablS5GripPsnr\endcsname{-0.00}
\expandafter\def\csname n@ablS5InstAxvFollow\endcsname{-6.6}
\expandafter\def\csname n@ablS5InstBxvSwap\endcsname{-13.2}
\expandafter\def\csname n@ablS5RealLpips\endcsname{+0.39}
\expandafter\def\csname n@ablS5RealPsnr\endcsname{+0.15}
\expandafter\def\csname n@ablS5SimLpips\endcsname{+0.30}
\expandafter\def\csname n@ablS5SimPsnr\endcsname{-0.25}
\expandafter\def\csname n@ablS5XvHid\endcsname{-0.61}
\expandafter\def\csname n@ablS5XvVis\endcsname{-1.01}
\expandafter\def\csname n@ablS6Fid120\endcsname{+3.1}
\expandafter\def\csname n@ablS6GripLpips\endcsname{+1.77}
\expandafter\def\csname n@ablS6GripPsnr\endcsname{-0.67}
\expandafter\def\csname n@ablS6InstAxvFollow\endcsname{+0.4}
\expandafter\def\csname n@ablS6InstBxvSwap\endcsname{-0.3}
\expandafter\def\csname n@ablS6RealLpips\endcsname{+0.57}
\expandafter\def\csname n@ablS6RealPsnr\endcsname{+0.03}
\expandafter\def\csname n@ablS6SimLpips\endcsname{-0.03}
\expandafter\def\csname n@ablS6SimPsnr\endcsname{+0.09}
\expandafter\def\csname n@ablS6XvHid\endcsname{+0.14}
\expandafter\def\csname n@ablS6XvVis\endcsname{+0.03}
\expandafter\def\csname n@ablarm1Fid120\endcsname{-3.8}
\expandafter\def\csname n@ablarm1GripLpips\endcsname{-1.00}
\expandafter\def\csname n@ablarm1GripPsnr\endcsname{+0.36}
\expandafter\def\csname n@ablarm1InstAxvFollow\endcsname{+0.1}
\expandafter\def\csname n@ablarm1InstBxvSwap\endcsname{-1.2}
\expandafter\def\csname n@ablarm1RealLpips\endcsname{-0.19}
\expandafter\def\csname n@ablarm1RealPsnr\endcsname{+0.40}
\expandafter\def\csname n@ablarm1SimLpips\endcsname{+0.12}
\expandafter\def\csname n@ablarm1SimPsnr\endcsname{+0.12}
\expandafter\def\csname n@ablarm1XvHid\endcsname{+0.00}
\expandafter\def\csname n@ablarm1XvVis\endcsname{-0.06}
\expandafter\def\csname n@baseFid\endcsname{103.3}
\expandafter\def\csname n@baseFps\endcsname{69.0}
\expandafter\def\csname n@baseMotionLpips\endcsname{.569}
\expandafter\def\csname n@baseMotionPsnr\endcsname{12.22}
\expandafter\def\csname n@baseNameFid\endcsname{Qwen-Image-Edit}
\expandafter\def\csname n@baseNameFps\endcsname{ReBot}
\expandafter\def\csname n@baseNameMotionLpips\endcsname{RoboTransfer}
\expandafter\def\csname n@baseNameMotionPsnr\endcsname{RoboRender + ref.}
\expandafter\def\csname n@baseNameRobotsLpips\endcsname{ReBot}
\expandafter\def\csname n@baseNameRobotsPsnr\endcsname{Qwen-Image-Edit}
\expandafter\def\csname n@baseNameSimLpips\endcsname{Color transfer}
\expandafter\def\csname n@baseNameSimPsnr\endcsname{Color transfer}
\expandafter\def\csname n@baseNameStaticLpips\endcsname{Qwen-Image-Edit}
\expandafter\def\csname n@baseNameStaticPsnr\endcsname{ReBot}
\expandafter\def\csname n@baseNameSvLpips\endcsname{Qwen-Image-Edit}
\expandafter\def\csname n@baseNameSvPsnr\endcsname{ReBot}
\expandafter\def\csname n@baseNameTmRwarp\endcsname{AlayaRenderer}
\expandafter\def\csname n@baseNameTmTlp\endcsname{RoboRender + ref.}
\expandafter\def\csname n@baseNameTsRwarp\endcsname{AlayaRenderer}
\expandafter\def\csname n@baseNameTsTlp\endcsname{Cosmos-Transfer2.5}
\expandafter\def\csname n@baseNameXvLpips\endcsname{Color transfer}
\expandafter\def\csname n@baseNameXvPsnr\endcsname{Color transfer}
\expandafter\def\csname n@baseRobotsLpips\endcsname{.348}
\expandafter\def\csname n@baseRobotsPsnr\endcsname{15.51}
\expandafter\def\csname n@baseSimLpips\endcsname{.394}
\expandafter\def\csname n@baseSimPsnr\endcsname{13.83}
\expandafter\def\csname n@baseStaticLpips\endcsname{.225}
\expandafter\def\csname n@baseStaticPsnr\endcsname{19.93}
\expandafter\def\csname n@baseSvLpips\endcsname{.213}
\expandafter\def\csname n@baseSvPsnr\endcsname{20.14}
\expandafter\def\csname n@baseTmRwarp\endcsname{1.12}
\expandafter\def\csname n@baseTmTlp\endcsname{4.86}
\expandafter\def\csname n@baseTsRwarp\endcsname{1.13}
\expandafter\def\csname n@baseTsTlp\endcsname{0.94}
\expandafter\def\csname n@baseXvLpips\endcsname{.499}
\expandafter\def\csname n@baseXvPsnr\endcsname{12.61}
\expandafter\def\csname n@fpsBestGen\endcsname{2.7}
\expandafter\def\csname n@fpsBestGenName\endcsname{RoboRender}
\expandafter\def\csname n@fpsCosmosGpus\endcsname{4}
\expandafter\def\csname n@fpsOursR\endcsname{16.9}
\expandafter\def\csname n@fpsOursRA\endcsname{14.5}
\expandafter\def\csname n@fpsOursRefRA\endcsname{4.3}
\expandafter\def\csname n@fpsPending\endcsname{0}
\expandafter\def\csname n@fpsRebot\endcsname{69}
\expandafter\def\csname n@fpsSpeedup\endcsname{5}
\expandafter\def\csname n@fpsTAlaya\endcsname{1.1}
\expandafter\def\csname n@fpsTAlayaC\endcsname{cno}
\expandafter\def\csname n@fpsTCosmos\endcsname{0.1}
\expandafter\def\csname n@fpsTCosmosC\endcsname{cno}
\expandafter\def\csname n@fpsTCosmosT\endcsname{0.1}
\expandafter\def\csname n@fpsTCosmosTC\endcsname{cno}
\expandafter\def\csname n@fpsTDR\endcsname{0.6}
\expandafter\def\csname n@fpsTDRC\endcsname{cno}
\expandafter\def\csname n@fpsTOurs\endcsname{14.5}
\expandafter\def\csname n@fpsTOursC\endcsname{cpart}
\expandafter\def\csname n@fpsTQwen\endcsname{0.2}
\expandafter\def\csname n@fpsTQwenC\endcsname{cno}
\expandafter\def\csname n@fpsTRebot\endcsname{69.0}
\expandafter\def\csname n@fpsTRebotC\endcsname{cyes}
\expandafter\def\csname n@fpsTRoboRender\endcsname{2.7}
\expandafter\def\csname n@fpsTRoboRenderC\endcsname{cno}
\expandafter\def\csname n@fpsTRoboTransfer\endcsname{2.3}
\expandafter\def\csname n@fpsTRoboTransferC\endcsname{cno}
\expandafter\def\csname n@fpsVsCosmosT\endcsname{120}
\expandafter\def\csname n@fpsVsQwen\endcsname{62}
\expandafter\def\csname n@infBlkErrZ0\endcsname{1.89}
\expandafter\def\csname n@infBlkErrZ3\endcsname{2.65}
\expandafter\def\csname n@infDBlkZ3\endcsname{+0.76}
\expandafter\def\csname n@infDRwarpZ5\endcsname{+0.29}
\expandafter\def\csname n@infDSwapZ3\endcsname{-3.2}
\expandafter\def\csname n@infDZ4k0RealLpips\endcsname{+13.98}
\expandafter\def\csname n@infDZ4k0SimPsnr\endcsname{-13.68}
\expandafter\def\csname n@infDZ4k0XvVis\endcsname{-11.62}
\expandafter\def\csname n@infDZ4k1RealLpips\endcsname{+9.21}
\expandafter\def\csname n@infDZ4k1SimPsnr\endcsname{-5.13}
\expandafter\def\csname n@infDZ4k1XvVis\endcsname{-2.52}
\expandafter\def\csname n@infDZ4k2RealLpips\endcsname{+6.45}
\expandafter\def\csname n@infDZ4k2SimPsnr\endcsname{-3.10}
\expandafter\def\csname n@infDZ4k2XvVis\endcsname{-1.20}
\expandafter\def\csname n@infDZ4k4RealLpips\endcsname{+3.95}
\expandafter\def\csname n@infDZ4k4SimPsnr\endcsname{-1.05}
\expandafter\def\csname n@infDZ4k4XvVis\endcsname{-0.18}
\expandafter\def\csname n@infDZ5RealLpips\endcsname{+0.22}
\expandafter\def\csname n@infDZ7wrongRealLpips\endcsname{+0.80}
\expandafter\def\csname n@infDZ7wrongSimPsnr\endcsname{-17.04}
\expandafter\def\csname n@infDZ7wrongXvVis\endcsname{-14.60}
\expandafter\def\csname n@infLpipsZ5\endcsname{24.54}
\expandafter\def\csname n@infRwarpZ0\endcsname{0.86}
\expandafter\def\csname n@infRwarpZ5\endcsname{1.15}
\expandafter\def\csname n@infSwapZ0\endcsname{94.4}
\expandafter\def\csname n@infSwapZ3\endcsname{91.2}
\expandafter\def\csname n@infZ0RealLpips\endcsname{24.32}
\expandafter\def\csname n@infZ0SimPsnr\endcsname{28.25}
\expandafter\def\csname n@infZ0XvVis\endcsname{25.87}
\expandafter\def\csname n@infZ4k0RealLpips\endcsname{38.30}
\expandafter\def\csname n@infZ4k0SimPsnr\endcsname{14.57}
\expandafter\def\csname n@infZ4k0XvVis\endcsname{14.25}
\expandafter\def\csname n@infZ4k1RealLpips\endcsname{33.53}
\expandafter\def\csname n@infZ4k1SimPsnr\endcsname{23.12}
\expandafter\def\csname n@infZ4k1XvVis\endcsname{23.35}
\expandafter\def\csname n@infZ4k2RealLpips\endcsname{30.77}
\expandafter\def\csname n@infZ4k2SimPsnr\endcsname{25.15}
\expandafter\def\csname n@infZ4k2XvVis\endcsname{24.67}
\expandafter\def\csname n@infZ4k4RealLpips\endcsname{28.27}
\expandafter\def\csname n@infZ4k4SimPsnr\endcsname{27.20}
\expandafter\def\csname n@infZ4k4XvVis\endcsname{25.69}
\expandafter\def\csname n@infZ5RealLpips\endcsname{24.54}
\expandafter\def\csname n@infZ7wrongRealLpips\endcsname{25.12}
\expandafter\def\csname n@infZ7wrongSimPsnr\endcsname{11.21}
\expandafter\def\csname n@infZ7wrongXvVis\endcsname{11.28}
\expandafter\def\csname n@nImageCols\endcsname{13}
\expandafter\def\csname n@oursFid\endcsname{95.2}
\expandafter\def\csname n@oursFirstImage\endcsname{13}
\expandafter\def\csname n@oursFps\endcsname{14.5}
\expandafter\def\csname n@oursMotionLpips\endcsname{.421}
\expandafter\def\csname n@oursMotionPsnr\endcsname{15.46}
\expandafter\def\csname n@oursRankFirst\endcsname{14}
\expandafter\def\csname n@oursRobotsLpips\endcsname{.295}
\expandafter\def\csname n@oursRobotsPsnr\endcsname{17.76}
\expandafter\def\csname n@oursSimLpips\endcsname{.072}
\expandafter\def\csname n@oursSimPsnr\endcsname{28.25}
\expandafter\def\csname n@oursStaticLpips\endcsname{.211}
\expandafter\def\csname n@oursStaticPsnr\endcsname{22.03}
\expandafter\def\csname n@oursSvLpips\endcsname{.211}
\expandafter\def\csname n@oursSvPsnr\endcsname{22.39}
\expandafter\def\csname n@oursTmRwarp\endcsname{0.97}
\expandafter\def\csname n@oursTmTlp\endcsname{6.51}
\expandafter\def\csname n@oursTsRwarp\endcsname{0.86}
\expandafter\def\csname n@oursTsTlp\endcsname{1.35}
\expandafter\def\csname n@oursXvLpips\endcsname{.289}
\expandafter\def\csname n@oursXvPsnr\endcsname{19.11}
\expandafter\def\csname n@simBiasGoogleOurs\endcsname{-0.063}
\expandafter\def\csname n@simBiasGoogleRaw\endcsname{-0.150}
\expandafter\def\csname n@simBiasGoogleVm\endcsname{-0.152}
\expandafter\def\csname n@simBiasOurs\endcsname{-0.034}
\expandafter\def\csname n@simBiasRaw\endcsname{-0.142}
\expandafter\def\csname n@simBiasVm\endcsname{-0.112}
\expandafter\def\csname n@simCellMaeOurs\endcsname{0.101}
\expandafter\def\csname n@simCellMaeRaw\endcsname{0.151}
\expandafter\def\csname n@simCellMaeVm\endcsname{0.136}
\expandafter\def\csname n@simCells\endcsname{37}
\expandafter\def\csname n@simCellsOursCloser\endcsname{17}
\expandafter\def\csname n@simCellsTie\endcsname{9}
\expandafter\def\csname n@simCellsVmCloser\endcsname{11}
\expandafter\def\csname n@simDMaeOurs\endcsname{-0.031}
\expandafter\def\csname n@simDMaeOursHi\endcsname{+0.007}
\expandafter\def\csname n@simDMaeOursLo\endcsname{-0.053}
\expandafter\def\csname n@simDMaeRaw\endcsname{+0.022}
\expandafter\def\csname n@simDMaeRawHi\endcsname{+0.045}
\expandafter\def\csname n@simDMaeRawLo\endcsname{-0.009}
\expandafter\def\csname n@simDMmrvOurs\endcsname{-0.007}
\expandafter\def\csname n@simDMmrvOursHi\endcsname{+0.057}
\expandafter\def\csname n@simDMmrvOursLo\endcsname{-0.062}
\expandafter\def\csname n@simDMmrvRaw\endcsname{+0.021}
\expandafter\def\csname n@simDMmrvRawHi\endcsname{+0.073}
\expandafter\def\csname n@simDMmrvRawLo\endcsname{-0.048}
\expandafter\def\csname n@simDPearsonOurs\endcsname{+0.074}
\expandafter\def\csname n@simDPearsonOursHi\endcsname{+0.313}
\expandafter\def\csname n@simDPearsonOursLo\endcsname{-0.252}
\expandafter\def\csname n@simDPearsonRaw\endcsname{+0.044}
\expandafter\def\csname n@simDPearsonRawHi\endcsname{+0.325}
\expandafter\def\csname n@simDPearsonRawLo\endcsname{-0.231}
\expandafter\def\csname n@simEpisodes\endcsname{2,184}
\expandafter\def\csname n@simFitAOurs\endcsname{0.8154}
\expandafter\def\csname n@simFitARaw\endcsname{0.7781}
\expandafter\def\csname n@simFitAVm\endcsname{0.7147}
\expandafter\def\csname n@simFitBOurs\endcsname{0.0300}
\expandafter\def\csname n@simFitBRaw\endcsname{-0.0650}
\expandafter\def\csname n@simFitBVm\endcsname{-0.0123}
\expandafter\def\csname n@simGraspMaeOurs\endcsname{0.176}
\expandafter\def\csname n@simGraspMaeRaw\endcsname{0.185}
\expandafter\def\csname n@simGraspMaeVm\endcsname{0.126}
\expandafter\def\csname n@simMaeOurs\endcsname{0.095}
\expandafter\def\csname n@simMaeRaw\endcsname{0.147}
\expandafter\def\csname n@simMaeVm\endcsname{0.125}
\expandafter\def\csname n@simMmrvOurs\endcsname{0.045}
\expandafter\def\csname n@simMmrvRaw\endcsname{0.073}
\expandafter\def\csname n@simMmrvVm\endcsname{0.052}
\expandafter\def\csname n@simPooledROurs\endcsname{0.90}
\expandafter\def\csname n@simPooledRRaw\endcsname{0.85}
\expandafter\def\csname n@simPooledRVm\endcsname{0.88}
\expandafter\def\csname n@simPooledRhoOurs\endcsname{0.90}
\expandafter\def\csname n@simPooledRhoRaw\endcsname{0.85}
\expandafter\def\csname n@simPooledRhoVm\endcsname{0.88}
\expandafter\def\csname n@simROurs\endcsname{0.82}
\expandafter\def\csname n@simRRaw\endcsname{0.79}
\expandafter\def\csname n@simRVm\endcsname{0.74}
\expandafter\def\csname n@simSlopeOurs\endcsname{0.82}
\expandafter\def\csname n@simSlopeRaw\endcsname{0.78}
\expandafter\def\csname n@simSlopeVm\endcsname{0.71}
\expandafter\def\csname n@simSuccMaeOurs\endcsname{0.064}
\expandafter\def\csname n@simSuccMaeRaw\endcsname{0.128}
\expandafter\def\csname n@simSuccMaeVm\endcsname{0.076}
\expandafter\def\csname n@simTasks\endcsname{9}
\expandafter\def\csname n@simTasksMaeWin\endcsname{7}
\expandafter\def\csname n@simTasksRwin\endcsname{7}

%% file: fig/teaser.tex
\begin{strip}
\centering
\includegraphics[width=\textwidth]{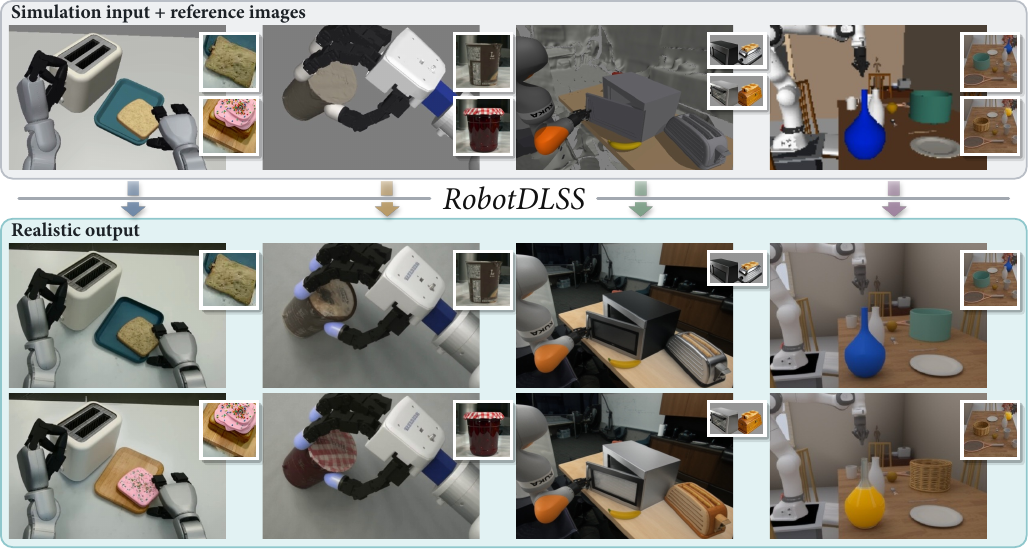}
\captionsetup{hypcap=false}
\captionof{figure}{\textbf{RobotDLSS renders simulation as realistic scenes based on a few reference images.} The top row shows simulator frames of four robots and scenes, each with two reference images (small cards). The middle and bottom rows show RobotDLSS outputs, which are photorealistic and pixel-aligned with the simulator, each rendered from the reference image shown on it.}
\captionsetup{hypcap=true}
\label{fig:teaser}%
\end{strip}

%% file: sec/0_abstract.tex
\begin{abstract}



Simulation is fundamental to scaling robot learning, yet images rendered in simulation differ significantly from real images. This visual sim-to-real gap limits the use of simulated data. No standardized sim-to-real rendering technique yet exists for robotics. Existing methods generalize poorly beyond specific scenarios, have weak geometric consistency, and lack flexibility across robotics applications. We present RobotDLSS, a one-step diffusion  renderer inspired by DLSS for video games. Given simulated images and a few reference real images of target scenes and objects, RobotDLSS synthesizes photorealistic, pixel-aligned video frames grounded in the references. RobotDLSS outperforms existing image-editing, video-generation, and neural-rendering methods on image quality for static and moving cameras over diverse robots, while running at 14.5 FPS on a single H100. We demonstrate two robotics applications: (i) RobotDLSS generates realistic training data. We train diffusion policy, $\pi_{0.5}$ and MolmoBot entirely on simulated data. They generalize to real-robot manipulation tasks and improve significantly  over ray-tracing with texture-swap augmentation. (ii) RobotDLSS enables accurate evaluation of real robot policies in simulation, outperforming hand-tuned visual matching in SIMPLER. 


\end{abstract}

%% file: sec/1_intro.tex
\input{tab/tab_table1}
\section{Introduction}
\label{sec:intro}

Simulation enables robot learning researchers to collect data and evaluate policies at a scale physical robots cannot match~\cite{procthor,li2024simpler}, yet simulated images still differ significantly from real ones, limiting the use of simulated data. A natural solution is to re-render simulated frames into realistic ones. However, as in Tab.~\ref{tab:capabilities}, existing methods fail to generalize, lack sufficient geometric consistency, offer limited controllability, or cannot achieve real-time inference.

The key challenge is the absence of pixel-aligned paired simulated and real videos. Therefore, existing methods train within a single domain: neural renderers~\cite{deepshading,chaitanya2017denoising,xiao2020neuralsupersampling,zeng2025renderformer} learn from simulated pairs, predicting high-quality, geometrically accurate, but synthetic-looking images, whereas generative approaches~\cite{batifol2025kontext,qwenimageedit2511,ali2025cosmospredict25,nvidia2026cosmos3} learn from real data and thus predict realistic but geometrically inconsistent outputs, while also running slowly. Moreover, for a robot policy to transfer well from simulation to the real world, we need not only higher-quality images but also simulation renderings that resemble the deployment workspace. This is a requirement that text or an environment map alone cannot fully specify~\cite{huang2026alayarenderer,liang2025diffusionrenderer}.We are motivated to develop a model that enables a robot practitioner to capture a few photos of a real-world environment and use the model to re-render simulated data to match that scene.

To this end, we present RobotDLSS, a one-step neural renderer that turns simulated videos into photorealistic, pixel-aligned videos ( \cref{fig:teaser}). Our core insights are twofold: first, we cast sim-to-real as \emph{conditional rendering} on reference images: instead of memorizing the target appearance in its weights, the network learns a general ability to render from references, so it can train on simulated pairs, and use real photos as references during inference. Second, geometric consistency and diffusion realism can be assigned to different network parts: a reference-grounded backbone without diffusion fuses the appearance of the references into the simulated geometry, and its features condition a pretrained diffusion head that predicts each frame in a single step.

RobotDLSS outperforms existing image-editing, video-generation, and neural-rendering methods on PSNR, LPIPS and FID~\cite{heusel2017fid} while running at \nv{fpsOursRA} FPS on a single H100 for images of size $448\times 256$. A Diffusion Policy~\cite{chi2023diffusionpolicy}, $\pi_{0.5}$~\cite{intelligence2025pi05}, and MolmoBot~\cite{deshpande2026molmobot} trained entirely on simulated data rendered by RobotDLSS achieve significantly higher real-robot success than policies trained on standard ray-traced data with texture-swap augmentation. In SIMPLER~\cite{li2024simpler}, RobotDLSS predicts real-world policy performance more faithfully than visual matching, without its photo overlays and hand-tuned textures. Our contributions are threefold:

\begin{itemize}[leftmargin=*,nosep]
\item We formulate sim-to-real rendering as conditional rendering on reference images and propose RobotDLSS, a reference-grounded backbone with a one-step diffusion head that renders photorealistic, pixel-aligned videos.
\item We introduce a training data synthesis pipeline for sim-to-real rendering that requires no pixel-aligned simulated and real videos.
\item We conduct extensive experiments on rendering quality, policy learning, and policy evaluation, where RobotDLSS consistently outperforms existing methods.
\end{itemize}

%% file: tab/tab_table1.tex
\begin{table*}[t]
\centering\footnotesize
\definecolor{tOneZebra}{gray}{0.96}%
\definecolor{tOneGrey}{gray}{0.45}%
\newcommand{\tOneW}{\fontsize{6}{6.6}\selectfont}
\newcommand{\tOneTwo}[2]{$\vcenter{\baselineskip=6.1pt\lineskiplimit=-9pt\lineskip=0pt\halign{\tabskip=0pt\hfil##\hfil\cr\hbox{#1}\cr\hbox{#2}\cr}}$}%
\newcommand{\tOneTwoL}[2]{$\vcenter{\baselineskip=6.1pt\lineskiplimit=-9pt\lineskip=0pt\halign{\tabskip=0pt##\hfil\cr\hbox{#1}\cr\hbox{#2}\cr}}$}%
\newcommand{\tOneFam}[3]{\multirow{#1}{*}{\rotatebox[origin=c]{90}{\tOneW\textcolor{tOneGrey}{\tOneTwo{#2}{#3}}}}}%
\newcommand{\tOneFamH}[2]{\tOneW\textcolor{tOneGrey}{\tOneTwoL{#1}{#2}}}%
\newcommand{\tOneInp}[1]{{\scriptsize\textcolor{tOneGrey}{#1}}}%
\newcommand{\tOneRule}{\arrayrulecolor{black!28}\specialrule{0.3pt}{1.2pt}{1.4pt}\arrayrulecolor{black}}%
\setlength{\aboverulesep}{0.3ex}\setlength{\belowrulesep}{0.45ex}\setlength{\cmidrulesep}{0pt}%
\renewcommand{\arraystretch}{1.0}%
\ifdefined\tOneBox\else\newsavebox{\tOneBox}\fi
\newcommand{\tOneFit}[2]{\sbox{\tOneBox}{\setlength{\tabcolsep}{0pt}#2}%
  \setlength{\tabcolsep}{\dimexpr(\textwidth-\wd\tOneBox)/(2*#1-2)\relax}#2}%
\newcommand{\tOneBody}{%
\begin{tabular}{@{}c l l cccccccc@{}}
\toprule
 & {\small Method} & {\small Input} & {\scriptsize\tOneTwo{Geometry}{Consistency}} & {\scriptsize\tOneTwo{Photo-}{realism}} & {\scriptsize\tOneTwo{Reference}{Control}} & {\scriptsize\tOneTwo{Instance}{Control}} & {\scriptsize\tOneTwo{Background}{In-fill}} & {\scriptsize\tOneTwo{Multi-view}{Consistency}} & {\scriptsize\tOneTwo{Temporal}{Consistency}} & {\scriptsize\tOneTwo{Real-time}{Speed}} \\
\midrule
\tOneFam{4}{Image}{Editing} & EPE~\cite{epe} & \tOneInp{RGB + G-buffer} & \cmark & \cmark & \xmark & \xmark & \xmark & \xmark & {\tOneW per frame} & \xmark \\
 & \cellcolor{tOneZebra}ReBot~\cite{fang2025rebot} & \cellcolor{tOneZebra}\tOneInp{RGB + static background} & \cellcolor{tOneZebra}\cmark & \cellcolor{tOneZebra}{\tOneW background} & \cellcolor{tOneZebra}{\tOneW background} & \cellcolor{tOneZebra}\xmark & \cellcolor{tOneZebra}{\tOneW\tOneTwo{static}{background}} & \cellcolor{tOneZebra}\xmark & \cellcolor{tOneZebra}\cmark & \multicolumn{1}{>{\columncolor{tOneZebra}[\tabcolsep][0pt]}c@{}}{\cmark} \\
 & Qwen-Image-Edit~\cite{qwenimageedit2511} & \tOneInp{RGB + text (+ references)} & {\tOneW roughly} & \cmark & \cmark & {\tOneW text only} & \cmark & \xmark & \xmark & \xmark \\
 & \cellcolor{tOneZebra}Nano Banana 2.1~\cite{nanobanana21} & \cellcolor{tOneZebra}\tOneInp{RGB + text (+ references)} & \cellcolor{tOneZebra}{\tOneW roughly} & \cellcolor{tOneZebra}\cmark & \cellcolor{tOneZebra}\cmark & \cellcolor{tOneZebra}{\tOneW text only} & \cellcolor{tOneZebra}\cmark & \cellcolor{tOneZebra}\xmark & \cellcolor{tOneZebra}\xmark & \multicolumn{1}{>{\columncolor{tOneZebra}[\tabcolsep][0pt]}c@{}}{\xmark} \\
\tOneRule
\tOneFam{4}{Video}{Generation} & Cosmos-Transfer2.5~\cite{ali2025cosmospredict25} & \tOneInp{depth\,/\,edges + text (+ reference)} & \cmark & {\tOneW partly} & {\tOneW\tOneTwo{single}{reference}} & {\tOneW text only} & \xmark & {\tOneW\tOneTwo{driving}{only}} & \cmark & \xmark \\
 & \cellcolor{tOneZebra}Cosmos3~\cite{nvidia2026cosmos3} & \cellcolor{tOneZebra}\tOneInp{depth\,/\,edges + text (+ first frame)} & \cellcolor{tOneZebra}\cmark & \cellcolor{tOneZebra}{\tOneW partly} & \cellcolor{tOneZebra}{\tOneW first frame} & \cellcolor{tOneZebra}{\tOneW text only} & \cellcolor{tOneZebra}\xmark & \cellcolor{tOneZebra}\xmark & \cellcolor{tOneZebra}\cmark & \multicolumn{1}{>{\columncolor{tOneZebra}[\tabcolsep][0pt]}c@{}}{\xmark} \\
 & RoboTransfer~\cite{liu2025robotransfer} & \tOneInp{depth + normals + reference} & {\tOneW roughly} & \xmark & {\tOneW\tOneTwo{single}{reference}} & \xmark & {\tOneW\tOneTwo{static}{background}} & \cmark & {\tOneW flickers} & \xmark \\
 & \cellcolor{tOneZebra}RoboRender~\cite{huang2026roborender} & \cellcolor{tOneZebra}\tOneInp{depth + robot mask + text} & \cellcolor{tOneZebra}{\tOneW roughly} & \cellcolor{tOneZebra}{\tOneW partly} & \cellcolor{tOneZebra}\xmark & \cellcolor{tOneZebra}\xmark & \cellcolor{tOneZebra}\xmark & \cellcolor{tOneZebra}\xmark & \cellcolor{tOneZebra}{\tOneW flickers} & \multicolumn{1}{>{\columncolor{tOneZebra}[\tabcolsep][0pt]}c@{}}{\xmark} \\
\tOneRule
\tOneFam{3}{Neural}{Rendering} & DiffusionRenderer~\cite{liang2025diffusionrenderer} & \tOneInp{G-buffer + environment map} & \cmark & \xmark & \xmark & {\tOneW color only} & \xmark & \xmark & \cmark & \xmark \\
 & \cellcolor{tOneZebra}AlayaRenderer~\cite{huang2026alayarenderer} & \cellcolor{tOneZebra}\tOneInp{G-buffer + text} & \cellcolor{tOneZebra}{\tOneW roughly} & \cellcolor{tOneZebra}\xmark & \cellcolor{tOneZebra}\xmark & \cellcolor{tOneZebra}{\tOneW color only} & \cellcolor{tOneZebra}\xmark & \cellcolor{tOneZebra}\xmark & \cellcolor{tOneZebra}\cmark & \multicolumn{1}{>{\columncolor{tOneZebra}[\tabcolsep][0pt]}c@{}}{\xmark} \\
 & DLSS~5~\cite{nvidia2026dlss5} & \tOneInp{RGB + motion vectors} & \cmark & {\tOneW game-like} & \xmark & \xmark & \xmark & \xmark & \cmark & \cmark \\
\midrule
 & \cellcolor{oursbg}\textbf{Ours} & \cellcolor{oursbg}{\scriptsize RGB (+ G-buffer) + references} & \cellcolor{oursbg}\cmark & \cellcolor{oursbg}\cmark & \cellcolor{oursbg}\cmark & \cellcolor{oursbg}\cmark & \cellcolor{oursbg}{\tOneW\bfseries\tOneTwo{\textcolor{cyes}{reference}}{\textcolor{cyes}{grounded}}} & \cellcolor{oursbg}\cmark & \cellcolor{oursbg}{\tOneW\bfseries \textcolor{cyes}{autoregressive}} & \multicolumn{1}{>{\columncolor{oursbg}[\tabcolsep][0pt]}c@{}}{\tOneW\bfseries\tOneTwo{\textcolor{cyes}{\nv{fpsOursRA}\,FPS}}{\textcolor{cyes}{on 1 H100}}} \\
\bottomrule
\end{tabular}}%
\tOneFit{11}{\tOneBody}
\caption{\textbf{Comparison of sim-to-real rendering methods.} RobotDLSS combines geometry, multi-view and temporal consistency with photorealism, reference and instance control, and background in-fill. }\label{tab:capabilities}
\end{table*}


%% file: sec/2_related_work.tex
\section{Related Work}\label{sec:related}
\input{fig/fig_method}
\noindent\textbf{Sim-to-real rendering.} Image editing methods~\cite{qwenimageedit2511,nanobanana21} can follow reference images, but preserve geometry only roughly and are inconsistent over time. Video generation methods~\cite{ali2025cosmospredict25,nvidia2026cosmos3,liu2025robotransfer,huang2026roborender} focus on rendering a whole clip from text or a single reference image. Neural rendering methods~\cite{liang2025diffusionrenderer,huang2026alayarenderer,nvidia2026dlss5} follow the simulator's depth and surface normals (G-buffers), but cannot utilize real images of target scenes.
We summarize existing methods in Tab.~\ref{tab:capabilities}.
RobotDLSS preserves simulated geometry and generates realistic, temporally consistent output, while controlling per-instance appearance from multiple reference images.

\noindent\textbf{Visual policy learning in simulation.} Many efforts train RGB policies in simulation and transfer them to real robots. Domain randomization~\cite{tobin2017domain} varies textures and lighting so that policies are more robust to input appearance change. 
Pixel-level translation~\cite{bousmalis2018graspgan,james2019rcan,rao2020rlcyclegan,ho2021retinagan} learns a mapping for one fixed domain and must be retrained for each new scene. Gaussian-splat twins~\cite{qureshi2024splatsim,han2025re3sim,li2024robogsim} render captured scenes realistically, but require scanning every scene. SIMPLER~\cite{li2024simpler} evaluates real-robot policies in simulation with photo overlays and hand-tuned textures.

\noindent\textbf{Learning from synthetic data.} Learning from synthetic data has proven successful for many visual tasks where real labels are hard to obtain, including optical flow~\cite{teed2020raft}, point tracking~\cite{cotracker}, stereo matching~\cite{foundationstereo}, monocular depth~\cite{marigold,depthanythingv2}, and 6D object pose~\cite{foundationpose}. Following this line, we design a sim-to-real rendering framework that learns from synthetic pairs to render a scene from its reference images.

%% file: fig/fig_method.tex
\begin{figure*}[t]
\centering
\includegraphics[width=0.9\textwidth]{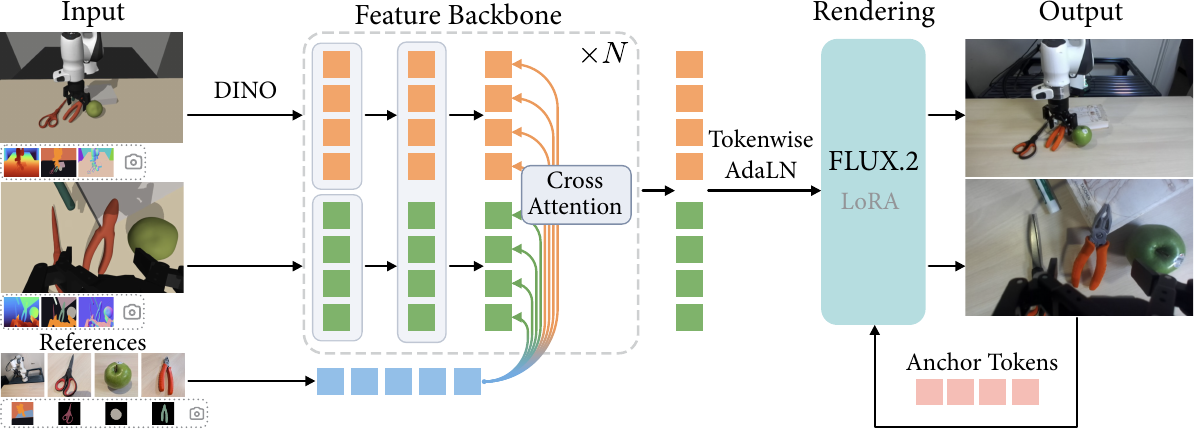}
\caption{\textbf{RobotDLSS framework.} Input frames from any number of cameras and reference images are encoded into tokens; G-buffers, instance
masks and camera parameters are optional inputs (dotted boxes). Each of the $N$ backbone blocks attends within each view,
across views, and to the references, with the attention scores modulated by camera rays and instances. The
output features condition FLUX.2 through token-wise AdaLN to render each view in one step, and earlier
outputs are read back as anchor tokens for temporal stability.}
\label{fig:method}
\end{figure*}

%% file: sec/3_method.tex
\section{RobotDLSS Framework}\label{sec:method}

The key challenges in sim-to-real rendering are twofold: (1) pixel-aligned pairs of simulated and real-world videos are difficult to obtain, and (2) the rendered output must remain both realistic-looking and geometrically consistent. Consequently, existing methods either train entirely in simulation, producing higher-quality but still synthetic-looking images, or learn diffusion models solely from real data, yielding realistic outputs while only loosely preserving geometry.

Our core insight is to cast sim-to-real rendering as a \emph{conditional rendering} problem over reference images: the network learns how to render from examples rather than memorizing the appearance of one particular domain. In doing so, it does not hard code the target-domain style in its weights. 
For example, given Blender-rendered references, the model can convert rasterized images into Blender-like renderings, or vice versa. At inference time, we provide real-image references.
This formulation also enables an architecture that addresses the second challenge. We first learn reference-grounded features using a transformer backbone without iterative diffusion, which keeps the output anchored to the simulated geometry. Because these features already encode rich information, they serve as conditioning features for finetuning a pretrained diffusion head with a strong realism prior, which predicts the output in a single step. Our framework is illustrated in \cref{fig:method}.

\subsection{Problem Formulation}\label{sec:problem}
We define a \emph{source} observation at time $t$ as the simulated frames $\mathbf{S}^v_t\in\mathbb{R}^{H\times W\times 3}$ from
$V$ cameras, each camera $v$ optionally with its G-buffer $\mathbf{G}^v_t$ (depth, surface normals and an instance map) and camera parameters. We define the \emph{target} scene by a set of reference images $\mathcal{R}=\{\mathbf{R}_k\}_{k=1}^{K}$, such
as overview photos and close-ups of single objects. A reference may
carry its own camera parameter and instance map, but neither is required. Our goal is to learn a mapping
$f_{\mathrm{render}}:(\mathbf{S}^{1:V}_t,\mathbf{G}^{1:V}_t,\mathcal{R})\mapsto\hat{\mathbf{Y}}^{1:V}_t$, where $\hat{\mathbf{Y}}^{v}_t$ is a photorealistic frame
for camera $v$, pixel-aligned with $\mathbf{S}^v_t$, whose appearance follows target scene $\mathcal{R}$. Numbers of cameras $V$ and references $K$ are not predefined and can vary flexibly.

\subsection{Reference-grounded Feature Backbone}\label{sec:backbone}
 We design a simple transformer backbone that lets each source image patch retrieve its appearance from the references. In addition to content-driven attention, the network learns to modulate attention scores using camera parameters and instance masks when available, allowing it to optionally assign stronger attention between tokens of the same instance or at the same spatial location. The output of this transformer is a feature map of shape $V \times \frac{H}{16} \times \frac{W}{16} \times C$, where $C$ is the channel size and 16 is the patch size.

\noindent\textbf{Alternating attention.} Inspired by the attention block in VGGT~\cite{vggt}, which alternates attention within and across frames, we add a third attention operation that cross-attends to the references. Each input source view and reference image is encoded into tokens of $16\times16$ patches by a network initialized from DINOv3-L~\cite{dinov3}. We also add depth, normal, and Pl\"ucker ray encodings~\cite{zhang2024raydiffusion}, as well as instance-mask encodings when available, to these tokens. The tokens are then processed by $N$ attention blocks, illustrated in Fig.~\ref{fig:method}. Each block first attends within each camera view, then across views at the same timestep, and finally cross-attends between input and reference tokens to read appearance from the references. Standard attention selects where to read based solely on token content, which can be ambiguous when a scene contains similar surfaces or objects. We therefore modulate the attention score $s$ so that geometry and object instances can directly guide where each patch reads. For an input token $u$ and a reference token $k$,

\begin{equation}\label{eq:score}
s(u,k)=\underbrace{\mathbf{q}_u^{\top}\mathbf{k}_k/\sqrt{d}}_{\text{content}}
+\underbrace{b^{\mathrm{ray}}(u,k)}_{\text{geometry}}
+\underbrace{\lambda\,\phi_u^\top \phi_k}_{\text{instance}},
\end{equation}

where $\mathbf{q}_u$ and $\mathbf{k}_k$ are the query and the key of dimension $d$, so the first term is the standard
attention score, $b^{\mathrm{ray}}$ is the ray score, $\phi_u$ and $\phi_k$ are the instance embeddings of the
two tokens, and $\lambda$ is a learned weight, a trainable parameter for each attention head. 
A missing camera or instance map simply sets the ray score or instance score to zero.
We describe the ray score and the instance embeddings next.

\noindent\textbf{Attention score modulation.} Each reference token $k$ defines a viewing ray with camera origin $\mathbf{o}_k$ and camera direction $\mathbf{d}_k$ toward this patch. We project this ray onto the source view containing $u$, giving the 2D coordinates $p'_{kj}=\Pi_v(\mathbf{o}_k+z_j\mathbf{d}_k)$, where $\Pi_v$ is the camera projection of the source view and $z_j$, $j\in\{1,\dots,J\}$, are depths sampled along the ray. We use $J=16$ and set $z_1$ and $z_J$ to the minimum and maximum depths of the source view, or to $0.3$ m and $8$ m when source-view depth is unavailable.

Let $g$ denote a gate function for each attention head, with $g=\mathrm{FC}([\mathbf{k}_u, \mathbf{k}_k])\,\sigma(\mathrm{FC}(\phi_k))$ and $\mathrm{FC}$ a fully connected layer, and let the weight of each projected point be $w_{kj}=\mathrm{softmax}_j\!\left(\mathrm{FC}(\mathbf{k}_k)_j-(\log z_j-\log z^*_k)^2\right)$, where $z^*_k$ is the ground-truth depth of the ray when the depth at reference token $k$ is available. This weighting makes $w_{kj}$ tend to concentrate around the ground-truth depth by default. 
 Let $\kappa$ be a Gaussian kernel that peaks at zero and decays with distance. The ray score of input token $u$ with respect to source view $v$ and reference token $k$ is in Eq.~\ref{eq:ray}.

\begin{equation}\label{eq:ray}
b^{\mathrm{ray}}(u,k)=g(\mathbf{k}_u, \mathbf{k}_k, \phi_k) \sum_{j=1}^{J}w_{kj}\,\kappa\big(u-p'_{kj}\big),
\end{equation}

This formulation encourages the network to allocate stronger attention between corresponding spatial positions in reference images and source views, while allowing it to override this prior when necessary, since the same location may change in dynamic scenes. Instance embeddings $\phi_u, \phi_k$ are extracted by a small CNN. The input to this  CNN is an instance map of shape $H\times W\times I$, with $I=64$. Letting $c_i$ and $c_j$ denote the instance map tensor at positions $i$ and $j$, if pixels $i$ and $j$ belong to the same instance, then $\langle c_i, c_j\rangle = 1$; otherwise, $\langle c_i, c_j\rangle = 0$. This differs from assigning each instance a fixed code, which is impossible in an open-world setting with arbitrary objects.


\subsection{One-Step Rendering Head}\label{sec:head}
\input{fig/fig_temporal}

The backbone outputs a feature map of shape $V \times \frac{H}{16} \times \frac{W}{16} \times C$, in which each token fuses appearance information from the source view and the target references. Decoding this feature map with a feed-forward network such as a UNet~\cite{ronneberger2015unet} tends to produce blurry images, while iterative diffusion can slow down generation and introduce randomness and inconsistency. We therefore build the rendering head on the FLUX.2 diffusion generator~\cite{bfl2026fluxklein}. FLUX.2 also operates on $16\times16$ patches, so its latent tokens correspond one-to-one with the backbone output. Moreover, given its strong pretrained realism prior and the rich information in our backbone features, we finetune FLUX.2 with LoRA~\cite{lora} for one-step generation, achieving both consistent, low-randomness predictions and realistic appearance.

\noindent\textbf{Token-wise AdaLN injection.} The FLUX head is applied separately to each camera view. For camera view $v$, the backbone feature has shape $L\times C$, where $L=\frac{H}{16}\times\frac{W}{16}$. The FLUX head input consists of noise $\epsilon$ and the VAE latent of the source-view image $\mathbf{S}^v_t$, both of shape $\mathbb{R}^{L\times C_f}$, where $C_f$ is the channel size of the FLUX VAE. These inputs are concatenated into a tensor of shape $2L\times C_f$ and passed through 25 FLUX blocks. In each block, we extend the existing AdaLN modules (colored in \textcolor{figyellowdark}{yellow}). In the original FLUX, a linear projection of diffusion noise level $\sigma \in [0, 1]$ predicts the AdaLN parameters $\alpha, \gamma, \beta \in \mathbb{R}^{C_f}$; the  AdaLN modulation is given in Eq.~\ref{eq:gate}.

\begin{align}
\tilde{h} &= (1+\gamma)\odot\mathrm{Norm}(h)+\beta \label{eq:scaleshift}\\
h &= h+\alpha\odot\mathrm{Attn}(\tilde{h}) \label{eq:gate}
\end{align}

As shown in Fig.~\ref{fig:temporal}, we add a new MLP that projects the backbone feature $f$ into token-wise parameters, which are added to the original parameters to yield $\alpha, \gamma, \beta \in \mathbb{R}^{L\times C_f}$, while reusing the same AdaLN mechanism. Since the block input $\mathbf{h}\in\mathbb{R}^{2L\times C_f}$ contains both the noise and VAE latent tokens, AdaLN is applied separately to each half.


\noindent\textbf{One-step generation.} Unlike text-to-image generation, where the model must imagine both the layout and
the appearance, our simulated frame already determines the layout, and the backbone features ground the appearance. 
We believe iterative denoising is unnecessary to render these inputs realistically. We therefore finetune FLUX to generate each image in a single step from pure noise where $\sigma{=}1$. Similar to single-step image translation~\cite{parmar2024img2imgturbo}, with only one step, the VAE can decode FLUX output into the output
image during training, so the losses act directly on that image and their gradients pass through the step. Training draws
fresh noise for every sample, whereas inference uses a fixed noise, which makes the full renderer deterministic. The FLUX head and feature backbone are trained end-to-end.



\input{tab/tab_main}
\noindent\textbf{Anchor-token cross-attention.}  To generate temporally stable textures, we extend the FLUX head to read its own earlier outputs as anchor tokens $h_i^a$, where $h_i^a$ denotes the output tokens of the $i$-th block for anchor frame $a$. We select the first frame and the immediately preceding frame as anchors: the former keeps the appearance stable over the whole video, while the latter carries the most recent content. As shown in Fig.~\ref{fig:temporal}, the current frame then reads $h_i^a$ through an additional cross-attention. We apply a learnable gate to this cross-attention branch, initialized to zero, so that the single-frame model is unchanged at the start of training and learns how much to rely on context. The context contains only past outputs, and its keys and values are cached, so videos are rendered in a streaming manner at inference.

\noindent\textbf{Training with autoregression.} To reduce accumulated errors, following Self Forcing~\cite{selfforcing} and CausVid~\cite{yin2025causvid}, we feed the model its own outputs during training. The anchor tokens $h_i^a$ of the previous frame are randomly drawn from the model's own detached renders. 
Each video clip is split and distributed across training steps. At each step, the model reads outputs produced at previous steps.
We first train on single images without these temporal modules, and then 
insert the anchor cross-attention modules and apply self-rollout finetuning for temporal consistency.

\subsection{Training Data Synthesis}\label{sec:data}
\input{fig/fig_simpairs}
\input{fig/fig_augmentation}

Recasting sim-to-real rendering as a conditional rendering problem relaxes the training-data requirements: instead of pixel-aligned simulated and real videos, the model requires a source image, a target with the same geometry, and reference images that depict the target’s appearance. The source and target need not be simulated and real. We prepare such data by (i) synthesizing pairs in simulation, (ii) augmenting real images into simulation-like sources, and (iii) jointly recoloring targets and references so that the model must learn to use the references rather than memorize scenes.

\noindent\textbf{Training-pair synthesis in simulation.} As shown in Fig.~\ref{fig:simpairs}, we assemble assets into scenes—including robot arms in houses and on tabletops, humanoid and dexterous hands, and deformable objects—and render each scene with identical geometry but different rendering engines. For instance, a fast rasterized render serves as the source, while a high-quality physically based or path-traced Blender render serves as the target. We place additional cameras to capture close-ups of the scene and sample frames from other timesteps to serve as references.

\noindent\textbf{Sim-like augmentation.} To further enrich the training data, we propose an augmentation procedure that turns each target real image into a sim-like source image, as illustrated in Fig.~\ref{fig:augmentation}a. SAM~2~\cite{sam2} segments the photo into instances, each instance is painted with its mean color, and the result is shaded by one or two random lights using normals estimated by MoGe-2~\cite{moge2}, emulating rasterizer behavior. This puts real robots, objects, and rooms, e.g., from DROID~\cite{droid} and Open X-Embodiment~\cite{oxe}, on the training target.

\noindent\textbf{Joint recolor augmentation.} The model could still overfit by memorizing the image style of each training scene in its weights and ignoring the references. To prevent this, we jointly recolor the target and all references, both globally and per instance, while keeping the source colors unchanged, as in Fig.~\ref{fig:augmentation}b. The correct colors then appear only in the references, forcing the model to read them.

\noindent\textbf{In-fill masks.} Simulation sometimes models only parts of the workspace, such as robots, objects, and leaves the  background unmodeled. For these regions, the model must learn to retrieve content from the references rather than render it from the source alone. To this end, we apply random in-fill masks that block out certain regions of the source input.




%% file: fig/fig_temporal.tex
\begin{figure}[t]
\centering
\includegraphics[width=\linewidth]{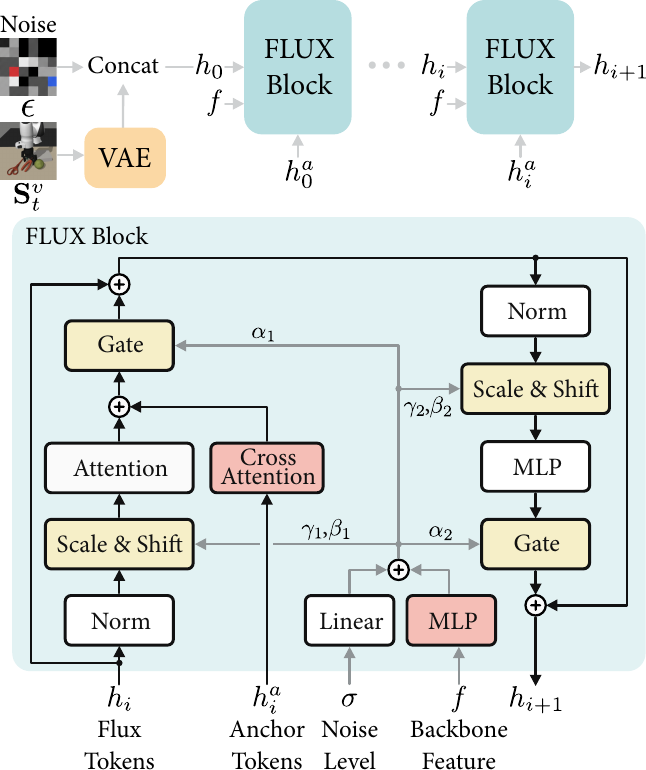}
\caption{\textbf{One-step rendering head.} Noise $\epsilon$ and the VAE latent of $\mathbf{S}^v_t$ are concatenated into
FLUX tokens. In each block, we project the backbone feature $f$ into token-wise AdaLN parameters, and add 
a cross-attention that reads the anchor tokens $h_i^a$. We mark extended modules in \textcolor{figyellowtext}{yellow} and new modules in \textcolor{figdarkred}{red}.}
\label{fig:temporal}
\end{figure}

%% file: tab/tab_main.tex
\begin{table*}[t]
\centering\scriptsize
\setlength{\tabcolsep}{2.0pt}
\renewcommand{\arraystretch}{1.1}
\resizebox{\textwidth}{!}{%
\begin{tabular}{@{}l cc cc cc cc cc cc cc cc c c@{}}
\toprule
 & \multicolumn{6}{c}{Real target} & \multicolumn{2}{c}{\multirow{2}{*}[-0.4ex]{Sim-to-sim}} & \multicolumn{4}{c}{Background in-fill} & \multicolumn{4}{c}{Temporal consistency} & & \\
\cmidrule(lr){2-7}\cmidrule(lr){10-13}\cmidrule(lr){14-17}
 & \multicolumn{2}{c}{Static} & \multicolumn{2}{c}{Motion} & \multicolumn{2}{c}{Diverse robots} & \multicolumn{2}{c}{} & \multicolumn{2}{c}{Same view} & \multicolumn{2}{c}{Cross view} & \multicolumn{2}{c}{Static camera} & \multicolumn{2}{c}{Moving camera} & & \\
\cmidrule(lr){2-3}\cmidrule(lr){4-5}\cmidrule(lr){6-7}\cmidrule(lr){8-9}\cmidrule(lr){10-11}\cmidrule(lr){12-13}\cmidrule(lr){14-15}\cmidrule(lr){16-17}
Method & LPIPS$\downarrow$ & PSNR$\uparrow$ & LPIPS$\downarrow$ & PSNR$\uparrow$ & LPIPS$\downarrow$ & PSNR$\uparrow$ & LPIPS$\downarrow$ & PSNR$\uparrow$ & LPIPS$\downarrow$ & PSNR$\uparrow$ & LPIPS$\downarrow$ & PSNR$\uparrow$ & $R_\mathrm{warp}{\to}1$ & tLP$\downarrow$ & $R_\mathrm{warp}{\to}1$ & tLP$\downarrow$ & FID$\downarrow$ & FPS$\uparrow$ \\
\midrule
\input{tab/tab_main_body.tex} 
\bottomrule
\end{tabular}}
\caption{\textbf{Comparison with sim-to-real rendering methods.} RobotDLSS achieves the best image quality in every setting and the second-highest speed, trailing the best baselines only on some temporal metrics. FPS is on one H100 GPU for $448\times 256$ images.}
\label{tab:main}
\end{table*}

%% file: tab/tab_main_body.tex
Sim input & .580 & 11.91 & .580 & 13.17 & .540 & 12.90 & .435 & 11.55 & .590 & 11.93 & .531 & 12.06 & 0.21 & 1.43 & 0.50 & 7.63 & 207.4 & -- \\
Color transfer & .606 & 11.59 & .621 & 11.45 & .620 & 11.41 & \rktwo{.394} & \rktwo{13.83} & .581 & 11.75 & \rktwo{.499} & \rktwo{12.61} & 0.21 & 1.44 & 0.67 & 7.50 & 215.5 & 6.1 \\
\midrule
ReBot~\cite{fang2025rebot} & .262 & \rktwo{19.93} & -- & -- & \rktwo{.348} & 14.99 & -- & -- & .259 & \rktwo{20.14} & -- & -- & -- & -- & -- & -- & 134.7 & \rkone{69.0} \\
Qwen-Image-Edit~\cite{qwenimageedit2511} & \rktwo{.225} & 19.21 & .623 & 11.02 & .350 & \rktwo{15.51} & .400 & 13.33 & \rktwo{.213} & 19.53 & .595 & 10.39 & 9.24 & 4.04 & 7.93 & 12.38 & \rktwo{103.3} & 0.2 \\
\midrule
Cosmos-Transfer2.5~\cite{ali2025cosmospredict25} & .562 & 13.83 & .575 & 11.43 & .510 & 13.28 & .568 & 10.65 & .554 & 13.92 & .582 & 11.22 & \rktwo{0.88} & \rkone{0.94} & 1.33 & \rktwo{4.88} & 143.1 & 0.1 \\
Cosmos3-Super~\cite{nvidia2026cosmos3} & .578 & 12.10 & .626 & 10.94 & -- & -- & -- & -- & -- & -- & -- & -- & -- & -- & -- & -- & 155.9 & 0.1 \\
RoboTransfer~\cite{liu2025robotransfer} & .503 & 13.93 & \rktwo{.569} & 11.98 & .526 & 12.16 & .646 & 11.02 & .501 & 14.01 & .651 & 9.97 & 2.39 & 2.06 & 1.47 & 4.90 & 192.9 & 2.3 \\
RoboRender~\cite{huang2026roborender} & .653 & 12.22 & .624 & 11.82 & .623 & 10.66 & -- & -- & .659 & 12.16 & -- & -- & 2.76 & 1.35 & 2.69 & 4.98 & 167.4 & 2.7 \\
RoboRender + ref. & .324 & 18.37 & .582 & \rktwo{12.22} & .547 & 11.98 & -- & -- & .325 & 18.25 & -- & -- & 3.04 & 1.21 & 3.34 & \rkone{4.86} & 131.6 & 2.7 \\
\midrule
DiffusionRenderer~\cite{liang2025diffusionrenderer} & .600 & 11.03 & .624 & 10.58 & .743 & 6.40 & .514 & 11.07 & .597 & 11.07 & .567 & 10.15 & 1.24 & \rktwo{1.15} & 0.84 & 7.48 & 198.6 & 0.6 \\
AlayaRenderer~\cite{huang2026alayarenderer} & .649 & 9.76 & .658 & 10.72 & .700 & 7.70 & .735 & 7.80 & .595 & 11.83 & .665 & 9.86 & \rkone{1.13} & 1.23 & \rktwo{1.12} & 8.28 & 214.5 & 1.1 \\
\midrule
\rowcolor{oursbg}
\textbf{RobotDLSS (Ours)} & \rkone{.211} & \rkone{22.03} & \rkone{.421} & \rkone{15.46} & \rkone{.295} & \rkone{17.76} & \rkone{.072} & \rkone{28.25} & \rkone{.211} & \rkone{22.39} & \rkone{.289} & \rkone{19.11} & 0.86 & 1.35 & \rkone{0.97} & 6.51 & \rkone{95.2} & \rktwo{14.5} \\

%% file: fig/fig_simpairs.tex
\begin{figure}[t]
\centering
\includegraphics[width=\linewidth]{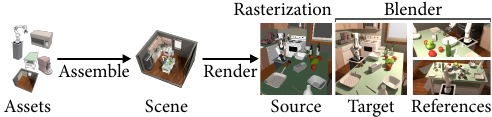}
\caption{\textbf{Training-pair synthesis in simulation.} Each scene is rendered with identical geometry by different
engines: a fast rasterized render serves as the source and a Blender render as the target. Blender renders from additional cameras serve as references. }
\label{fig:simpairs}
\end{figure}

%% file: fig/fig_augmentation.tex
\begin{figure}[t]
\centering
\includegraphics[width=\linewidth]{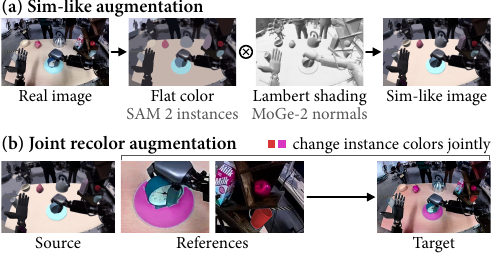}
\caption{\textbf{Augmentation visualization.} Sim-like augmentation paints each instance with its mean color and shades it with random lights. Joint recolor augmentation recolors the target and all references while keeping the source unchanged.}
\label{fig:augmentation}
\end{figure}

%% file: sec/4_experiment.tex

\section{Experiments}\label{sec:exp}
We evaluate rendering quality and robotics applications.

\input{fig/fig_compare}
\noindent\textbf{Training data.} We construct simulated pairs (\cref{sec:data}) from houses in iTHOR~\cite{ai2thor}, ProcTHOR~\cite{procthor}, and MolmoSpaces~\cite{molmospaces}; from tabletop scenes with Objaverse~\cite{objaverse} and PartNet-Mobility~\cite{sapien} objects; and from simulated humanoids and dexterous-hand URDFs~\cite{menagerie2022github}. Real images, converted into source images via sim-like augmentation, come from the robot datasets DROID~\cite{droid}, GR00T~\cite{gr00tn1_2025, gao2026dreamdojo}, OpenX~\cite{oxe}, AgiBot~\cite{agibot}, RH20T~\cite{rh20t}, Galaxea~\cite{galaxea} and RoboMIND~\cite{robomind}, as well as from multi-view captures  uCO3D~\cite{uco3d}, DL3DV~\cite{dl3dv}, MVImgNet~\cite{mvimgnet} and ARKitScenes~\cite{arkitscenes} (full list in \cref{app:train}). The data span about 47k scenes and 109M frames, sampled equally from simulation and real data. Our ablation in Tab.~\ref{tab:abl_train} shows that simulation data contributes the most and that removing real data hurts realism but does not hurt reference grounding ability. 

\noindent\textbf{Benchmark.} As no benchmark offers pixel-aligned simulated and real frames together with reference images, we build one from three sources. (1) we collect 20 episodes of a Franka FR3 manipulating 12 scanned objects, recorded by two static cameras and a wrist camera; we calibrate the cameras and track all objects with FoundationPose~\cite{foundationpose}, so that each real frame has a pixel-aligned simulated frame. (2) we reconstruct scenes from clips from HouseCat6D~\cite{housecat6d}, PhoCaL~\cite{phocal}, HOPE-Video~\cite{hope}, HRDexDB~\cite{hrdexdb}, and DREAM~\cite{dream}, rendered with their meshes and poses, covering moving cameras and dexterous hands. (3) we create 480 pairs from 175 simulation scenes held out from training. In total, the benchmark has 159 real clips with 7{,}894 frames and 480 simulated pairs with 891 views (\cref{tab:sets}). References are photos of the empty workspace and object close-ups, or other camera views. For in-fill, we remove the source background and give references from the same camera (\emph{same view}) or from other cameras only (\emph{cross view}). No benchmark scene is seen in training. 

\noindent\textbf{Metrics and baselines.} We report LPIPS~\cite{lpips}, PSNR, FID~\cite{heusel2017fid}, and FPS on one H100 GPU. For temporal consistency, with $\hat y_t$ and $y_t$ the output and real frames, we report $\mathrm{tLP}=\mathbb{E}_t\,|\mathrm{LPIPS}(\hat y_t,\hat y_{t-1})-\mathrm{LPIPS}(y_t,y_{t-1})|$~\cite{chu2020tecogan}, which measures how the output changes between frames, and $R_\mathrm{warp}=E_\mathrm{warp}(\hat y)/E_\mathrm{warp}(y)$, with the warping error~\cite{lai2018blind} $E_\mathrm{warp}(y)=\mathbb{E}_{t}\,|y_t-\mathcal{W}_t(y_{t-1})|$ and $\mathcal{W}_t$ the exact scene motion from frame $t{-}1$ to $t$. $R_\mathrm{warp}$ is best at 1; larger means flicker, much smaller means over-smoothing. All methods are given the same simulated frames and references as input. Color transfer is a simple baseline that aligns the average color per instance to references.


\subsection{Main Results}\label{sec:results}
As shown in \cref{tab:main} and \cref{fig:compare}, RobotDLSS ranks first in all  image quality measures. On static cameras, RobotDLSS reaches \nv{oursStaticPsnr}\,dB PSNR against \nv{baseStaticPsnr}\,dB for the best baseline. Qwen-Image is close in LPIPS, but its scene geometry drifts, and its performance falls behind on moving cameras. On held-out simulation, RobotDLSS reaches \nv{oursSimPsnr}\,dB, while no baseline outperforms simple color transfer (\nv{baseSimPsnr}\,dB). Existing methods cannot accurately use appearance from references. With references from other cameras only, RobotDLSS reaches \nv{oursXvPsnr}\,dB for in-filling against \nv{baseXvPsnr}\,dB, as the attention transfers content across views. RobotDLSS keeps its warping error close to that of real videos ($R_\mathrm{warp}$ \nv{oursTsRwarp} and \nv{oursTmRwarp}) and runs at \nv{fpsOursRA}\,FPS, about \nv{fpsSpeedup}$\times$ faster than   generative baselines; only ReBot, which pastes real background over simulated scenes, is faster. Video models reach lower tLP  at much lower fidelity.

\noindent\textbf{Ablations and limitations.} We present the ablation studies in \cref{sec:ablation} and discuss limitations in \cref{app:limits}.

\subsection{Robotics Applications}\label{sec:realrobot}
\input{fig/fig_policy}
\input{tab/real_main_table}
\noindent\textbf{Sim-to-real policy learning.} We test whether RobotDLSS improves real-world transfer of policies trained in simulation (\cref{fig:policy}), on a Franka FR3 with front and wrist cameras and three block tasks: \emph{stack}, \emph{flip}, and \emph{rotate}. For each task, 1{,}000 simulated demonstrations are rendered by ray tracing (RT), RT with texture swap~\cite{tobin2017domain,deng2025graspvla,chen2025robotwin2}, or RobotDLSS with real workspace references. We train a Diffusion Policy (DP)~\cite{chi2023diffusionpolicy} per task and one multi-task $\pi_{0.5}$~\cite{intelligence2025pi05}.

In \cref{tab:real_robot}, RobotDLSS data give the highest real success rate in all six task and policy settings. Averaged over tasks, success rises from 17\% (RT) and 44\% (texture swap) to 61\% for DP, and from 36\% and 65\% to 80\% for $\pi_{0.5}$, while all variants perform similarly in simulation. With RobotDLSS data, $\pi_{0.5}$ recovers from a missed grasp in 9 of 15 \emph{stack} episodes, against 1 of 14 and 1 of 11, as in \cref{tab:regrasp}.

\noindent\textbf{Rendering MolmoSpaces with RobotDLSS.} We further train MolmoBot~\cite{deshpande2026molmobot} on its large-scale pick-and-place data simulated in MolmoSpaces~\cite{molmospaces}. We develop a pipeline that combines a generative model with RobotDLSS. For each episode, we use FLUX.2~\cite{bfl2026fluxklein} to generate realistic images of workspace and objects based on the first simulated frame, and RobotDLSS renders all frames with these images as references. The generative model thus sets a new appearance once per episode, while RobotDLSS keeps it consistent across frames and cameras. No real photos are required. In 30 paired real runs with six objects and two bowls, RobotDLSS data raise success from 47\% to 63\%.


\input{fig/fig_r2s}
\input{fig/fig_simpler}

\noindent\textbf{Real-to-sim policy evaluation.} SIMPLER~\cite{li2024simpler} evaluates real-world policies in simulation and narrows the visual gap through hand-tuned \emph{visual matching} (\cref{fig:r2s}). Despite these efforts, it still underestimates real-world success rates by 11.2 due to the remaining visual gap. In contrast, we render every simulated frame with RobotDLSS, using the same photo and close-ups of the objects and robot as references. Across nine tasks with RT-1~\cite{rt1}, RT-1-X~\cite{oxe}, and Octo~\cite{octo} (\nv{simCells} pairs), RobotDLSS nearly eliminates the systematic underestimation of real-world success in simulation, reducing the bias to 3.4 from 11.2 and 14.2. We define the bias as the signed error in the real-to-sim success-rate difference. Metric definitions are detailed in \cref{app:bench}.

%% file: fig/fig_compare.tex
\begin{figure*}[t]
\centering
\includegraphics[width=\textwidth]{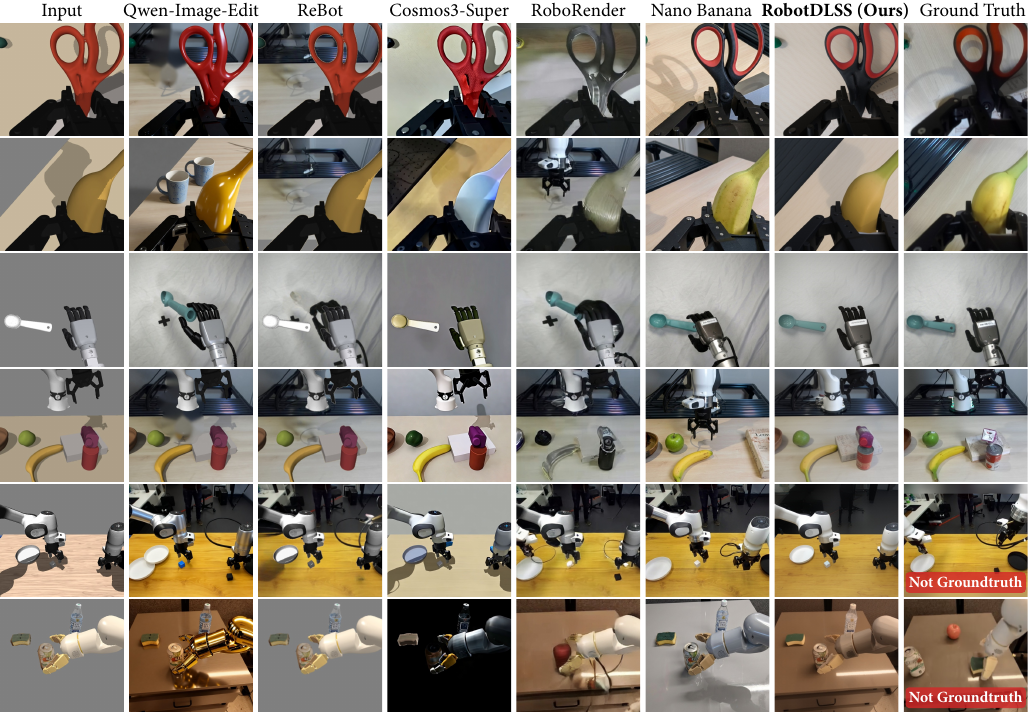}
\caption{\textbf{Qualitative comparison.} Each row renders one simulated frame (first column) with every method; the last column is the real frame. Rows 1, 2, and 4 are from our Franka recordings, row 3 is a dexterous hand from HRDexDB~\cite{hrdexdb}, row 5 is the bimanual setup of DuoBench~\cite{julg2026duobench}, and row 6 is the Google Robot environment of SIMPLER~\cite{li2024simpler}. The last two rows have no pixel-aligned real frame and show a real image of the target domain. In row 4, our milk box differs due to a pose-tracking error.}
\label{fig:compare}
\end{figure*}

%


%% file: fig/fig_policy.tex
\begin{figure}[t]
\centering
\includegraphics[width=\linewidth]{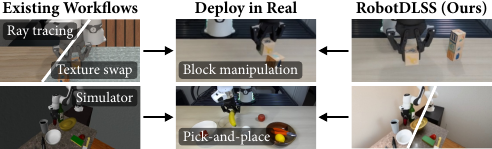}
\caption{\textbf{Sim-to-real policy learning.} Existing workflows train on simulator renders (left); we train on their RobotDLSS renders (right), and deploy our policies on a real robot.}
\label{fig:policy}
\end{figure}

%% file: tab/real_main_table.tex
\begin{table}[t]
\centering
\footnotesize
\setlength{\tabcolsep}{4.2pt}
\begin{tabular}{@{}l@{\hspace{6pt}}lcccccc@{}}
\toprule
 & & \multicolumn{3}{c}{DP~\cite{chi2023diffusionpolicy}} & \multicolumn{3}{c@{}}{$\pi_{0.5}$~\cite{intelligence2025pi05}} \\
\cmidrule(lr){3-5}\cmidrule(l){6-8}
Task & Training data & \textcolor{gray}{Sim} & SR & Prog. & \textcolor{gray}{Sim} & SR & Prog. \\
\midrule
\multirow{3}{*}{Stack} & RT & \textcolor{gray}{90} & 0 & 7 & \textcolor{gray}{98} & 40 & 60 \\
 & RT + Texture Swap~\cite{deng2025graspvla} & \textcolor{gray}{82} & 7 & 30 & \textcolor{gray}{96} & 63 & 77 \\
 & \cellcolor{oursbg}RobotDLSS (Ours) & \cellcolor{oursbg}\textcolor{gray}{80} & \cellcolor{oursbg}\textbf{20} & \cellcolor{oursbg}\textbf{57} & \cellcolor{oursbg}\textcolor{gray}{94} & \cellcolor{oursbg}\textbf{77} & \multicolumn{1}{>{\columncolor{oursbg}[\tabcolsep][0pt]}c@{}}{\textbf{82}} \\
\cmidrule(l){2-8}
\multirow{3}{*}{Flip} & RT & \textcolor{gray}{84} & 19 & 28 & \textcolor{gray}{70} & 19 & 52 \\
 & RT + Texture Swap~\cite{deng2025graspvla} & \textcolor{gray}{82} & 56 & 80 & \textcolor{gray}{68} & 56 & \textbf{79} \\
 & \cellcolor{oursbg}RobotDLSS (Ours) & \cellcolor{oursbg}\textcolor{gray}{82} & \cellcolor{oursbg}\textbf{81} & \cellcolor{oursbg}\textbf{89} & \cellcolor{oursbg}\textcolor{gray}{68} & \cellcolor{oursbg}\textbf{69} & \multicolumn{1}{>{\columncolor{oursbg}[\tabcolsep][0pt]}c@{}}{78} \\
\cmidrule(l){2-8}
\multirow{3}{*}{Rotate} & RT & \textcolor{gray}{100} & 31 & 36 & \textcolor{gray}{100} & 50 & 61 \\
 & RT + Texture Swap~\cite{deng2025graspvla} & \textcolor{gray}{90} & 69 & 77 & \textcolor{gray}{100} & 75 & 80 \\
 & \cellcolor{oursbg}RobotDLSS (Ours) & \cellcolor{oursbg}\textcolor{gray}{88} & \cellcolor{oursbg}\textbf{81} & \cellcolor{oursbg}\textbf{83} & \cellcolor{oursbg}\textcolor{gray}{100} & \cellcolor{oursbg}\textbf{94} & \multicolumn{1}{>{\columncolor{oursbg}[\tabcolsep][0pt]}c@{}}{\textbf{95}} \\
\midrule
 & & \multicolumn{6}{c@{}}{MolmoBot~\cite{deshpande2026molmobot}} \\
\cmidrule(l){3-8}
 & & \multicolumn{3}{c}{SR} & \multicolumn{3}{c@{}}{Prog.} \\
\multirow{2}{*}{\makecell[l]{Pick \&\\[-1pt]place}} & Simulator & \multicolumn{3}{c}{47} & \multicolumn{3}{c@{}}{59} \\
 & \cellcolor{oursbg}RobotDLSS (Ours) & \multicolumn{3}{>{\columncolor{oursbg}}c}{\textbf{63}} & \multicolumn{3}{>{\columncolor{oursbg}[\tabcolsep][0pt]}c@{}}{\textbf{68}} \\
\bottomrule
\end{tabular}
\caption{\textbf{Real-robot results.} Policies are trained on simulator frames that are ray-traced (RT) or texture-swapped, or on RobotDLSS-rendered frames. For MolmoBot, we use the official pre-rendered datasets. We report success rate (SR) and progress score (Prog); Sim denotes the success rate in simulation (\%). The progress score is defined in \cref{app:progress}.}
\label{tab:real_robot}
\end{table}

%% file: fig/fig_r2s.tex
\begin{figure}[t]
\centering
\includegraphics[width=\linewidth]{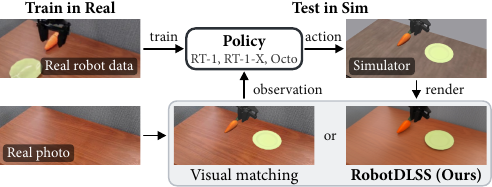}
\caption{\textbf{Real-to-sim policy evaluation.} Policies trained on real data are tested in simulation. Visual matching pastes sim robots and objects on real photos and tunes their textures by hand; we render the frame by RobotDLSS with the real photos as references.}
\label{fig:r2s}
\end{figure}

%% file: fig/fig_simpler.tex
\begin{figure}[t]
\centering
\pgfplotstableread{fig/simpler_cells.dat}\simplercells
\newsavebox{\simplermarkg}\newsavebox{\simplermarkw}
\sbox{\simplermarkg}{\tikz[baseline=-0.6ex]\draw[cgoogle, fill=cgoogle, fill opacity=0.75] plot[mark=*, mark size=1.5pt] coordinates {(0,0)};}
\sbox{\simplermarkw}{\tikz[baseline=-0.6ex]\draw[cwidowx, fill=cwidowx, fill opacity=0.75] plot[mark=triangle*, mark size=1.9pt] coordinates {(0,0)};}
\begin{tikzpicture}
\begin{groupplot}[group style={group name=simpler, group size=2 by 1, horizontal sep=7pt, y descriptions at=edge left},
  width=4.75cm, height=3.72cm, xmin=-0.03, xmax=1.03, ymin=-0.03, ymax=1.03,
  xtick={0,0.5,1}, ytick={0,0.5,1}, xticklabels={0,.5,1}, yticklabels={0,.5,1},
  tick label style={font=\small}, label style={font=\small}, title style={font=\small, yshift=-6pt},
  grid=major, grid style={cgrid, thin}, axis line style={black!60}, tick style={black!60},
  scatter/classes={0={mark=*, cgoogle, mark size=1.5pt, fill opacity=0.75},
  1={mark=triangle*, cwidowx, mark size=1.9pt, fill opacity=0.75}}]
\nextgroupplot[title={Visual matching~\cite{li2024simpler}}, ylabel={Success in simulation}]
  \fill[black, fill opacity=0.13] (axis cs:0,0) -- (axis cs:1,1) -- (axis cs:1,{\nvx{simFitAVm}+(\nvx{simFitBVm})}) -- (axis cs:0,{\nvx{simFitBVm}}) -- cycle;
  \addplot[black!45, dashed, domain=0:1, samples=2, forget plot] {x};
  \addplot[black!75, line width=0.8pt, domain=0:1, samples=2, forget plot] {\nvx{simFitAVm}*x+\nvx{simFitBVm}};
  \addplot[scatter, only marks, scatter src=explicit symbolic] table[x=real, y=vm, meta=robot]{\simplercells};
  \node[anchor=north west, font=\footnotesize, align=left, inner sep=1.5pt] at (axis cs:-0.03,1.03) {underestimates\\by 11.2 points};
  \node[anchor=south east, font=\footnotesize, inner sep=1.5pt] at (axis cs:1.03,-0.03) {slope \nv{simSlopeVm}};
\nextgroupplot[title={\textbf{RobotDLSS (Ours)}}]
  \fill[black, fill opacity=0.13] (axis cs:0,0) -- (axis cs:1,1) -- (axis cs:1,{\nvx{simFitAOurs}+(\nvx{simFitBOurs})}) -- (axis cs:0,{\nvx{simFitBOurs}}) -- cycle;
  \addplot[black!45, dashed, domain=0:1, samples=2, forget plot] {x};
  \addplot[black!75, line width=0.8pt, domain=0:1, samples=2, forget plot] {\nvx{simFitAOurs}*x+\nvx{simFitBOurs}};
  \addplot[scatter, only marks, scatter src=explicit symbolic] table[x=real, y=ours, meta=robot]{\simplercells};
  \node[anchor=north west, font=\footnotesize, align=left, inner sep=1.5pt] at (axis cs:-0.03,1.03) {underestimates\\by 3.4 points};
  \node[anchor=south east, font=\footnotesize, inner sep=1.5pt] at (axis cs:1.03,-0.03) {slope \nv{simSlopeOurs}};
\end{groupplot}
\node[anchor=north, font=\small, inner sep=0pt] at ($(simpler c1r1.south west)!0.5!(simpler c2r1.south east)+(0,-15pt)$)
  {Success in real\quad(\usebox{\simplermarkg}\,Google Robot\enspace\usebox{\simplermarkw}\,WidowX)};
\end{tikzpicture}

\vspace{1pt}
{\footnotesize\setlength{\tabcolsep}{3.4pt}
\begin{tabular}{@{}l c ccc c@{}}
\toprule
 & & \multicolumn{3}{c}{in success-rate points} & \\[-1pt]
\cmidrule(lr){3-5}
Observation & Hand-tuned & Bias$\,{\to}\,0$ & MAE$\downarrow$ & MMRV$\downarrow$ & $r\uparrow$ \\
\midrule
Sim (raw) & no & $-14.2$ & 14.7 & 7.3 & 0.79 \\
Visual matching~\cite{li2024simpler} & yes & $-11.2$ & 12.5 & 5.2 & 0.74 \\
\rowcolor{oursbg}
\textbf{RobotDLSS (Ours)} & \textbf{no} & $\mathbf{-3.4}$ & \textbf{9.5} & \textbf{4.5} & \textbf{0.82} \\
\bottomrule
\end{tabular}}
\caption{\textbf{Real-to-sim evaluation in SIMPLER.} Simulation systematically underestimates real-world success due to sim-to-real visual gap. RobotDLSS reduces this underestimation to 3.4.}
\label{fig:simpler}
\end{figure}

%% file: sec/5_conclusion.tex
\section{Conclusion}
\label{sec:conclusion}
We presented RobotDLSS, which renders realistic frames for  robotics simulation. We hope it helps the robotics community with sim-to-real training and better policy evaluation in simulation. We discuss its limitations and provide more experimental details in the supplementary material.

%% file: sec/6_llmstatement.tex
\section*{LLM Usage Statement}
In accordance with the CVPR 2027 LLM Policy, the authors disclose the following use of LLMs and generative AI tools in the preparation of this manuscript. The tool was Claude (Anthropic; models Opus~5.5 and Fable~5.2), used interactively through the Claude Code assistant.

\begin{itemize}
    \item \textbf{Writing and Editing Text:} Claude was used in all sections of the main paper and the supplementary material. It drafted and revised text from the authors' outlines, notes, and experimental results, and it edited author-written text for clarity and flow. The authors directed every revision, and then reviewed and edited all text.
    \item \textbf{Related Work and Citations:} Claude was used interactively to help identify, organize, and draft summaries of related literature, and to prepare the bibliography. All citations and technical attributions were subsequently verified against original sources by the authors.
    \item \textbf{Code, Implementation, and Data:} Claude assisted in generating boilerplate implementation code, utility scripts, and synthetic data processing routines. All code and pipelines were reviewed, debugged, and integrated by the authors.
    \item \textbf{Experiments and Analysis:} Claude assisted in drafting experimental setup scripts and the scripts that format result tables. All experimental hypotheses, baseline evaluations, and empirical analyses were designed, executed, and validated by the authors.
    \item \textbf{Figures and Visual Material:} Claude wrote the scripts that lay out and label the figures and plots from author-provided images, diagrams, and results, and it was used to refine author-created diagrams. The authors checked every figure.
    \item \textbf{Research Ideas and Claims:} No LLMs or generative AI tools were used for generating research ideas, formulating core hypotheses, or drawing scientific conclusions.
\end{itemize}

Generative models that are part of our method or of the compared baselines, such as FLUX.2 [klein], Qwen-Image-Edit, Nano Banana 2.1, and Cosmos, are research components, and the paper itself describes how they are used.

The authors take full responsibility for all submitted content, factual statements, and experimental findings in this work.

%% file: sec/X_suppl.tex
\clearpage
\setcounter{page}{1}
\maketitlesupplementary
\appendix
\renewcommand{\thefigure}{A\arabic{figure}}
\setcounter{figure}{0}
\renewcommand{\thetable}{A\arabic{table}}
\setcounter{table}{0}

\crefalias{section}{appendix}\crefalias{subsection}{subappendix}\crefalias{subsubsection}{subsubappendix}

\input{tab/numbers_suppl}
\section{Method Details}\label{app:method}
This section adds the details that the main paper leaves out for clarity. Code and model weights will be released.

\subsection{Model and Speed}\label{app:arch}
\noindent\textbf{Backbone.} The backbone has $N{=}18$ blocks of width 1024 with 16 heads, each applying the three attention operations of \cref{sec:backbone} followed by an MLP. The DINOv3-L/16~\cite{dinov3} patch encoder is fine-tuned with the rest of the model. Including DINOv3, the backbone has about 1.1B parameters. Depth, normals, cameras, and instance maps may each be missing at test time.

\noindent\textbf{Rendering head.} The head is FLUX.2 [klein] 4B~\cite{bfl2026fluxklein}, with 5 double-stream and 20 single-stream blocks, and the text prompt is left empty. We do not use language prompt, so we replace the 512 empty language prompt tokens with 16 learned tokens during training. Its original weights and its VAE stay frozen. We train LoRA adapters~\cite{lora} of rank 64 on its linear layers, together with the token-wise AdaLN and anchor cross-attention modules of \cref{sec:head}, 176M parameters in total.

\noindent\textbf{Speed.} We time the model on one H100 GPU with batch size 1 and the input at a 256\,px short side, after warm-up. References are encoded once per video (about \nv{refEncodeMs}\,ms for eight references) and cached. The timed build uses CUDA graphs and \texttt{torch.compile}. 

\subsection{Training Data and Schedule}\label{app:train}
\noindent\textbf{Mixture.} \Cref{tab:mixture} summarizes the training data by group. We sample simulated and real data equally, and no single scene exceeds 2.3\% of the samples. Each sample has four to eight references, taken from other frames, other cameras, and object close-ups of the same scene.

\noindent\textbf{Augmentation.} Besides the augmentations of \cref{sec:data}, sim-like sources receive one to three degradations such as blur, noise, or compression, and joint recoloring is applied to 80\% of the samples. Depth, normals, instance maps, and cameras are dropped at random, so that every input is optional at test time.

\noindent\textbf{In-fill.} In-fill masks cover one to three boxes, one large region, or the whole background. They are restricted to pixels that some reference shows, so the model learns to move content rather than to invent it. In part of the samples, all references from the source camera are removed, so the masked content must come from other cameras (\emph{cross-view} in-fill).

\noindent\textbf{Schedule.} We train in two stages (\cref{sec:head}). (1) In the image stage, the backbone and the FLUX.2 head are trained end to end on single frames. (2) In the temporal stage, we add the anchor cross-attention and fine-tune with self-rollouts; half of the samples are 9-frame clips, mostly from moving cameras, and the rest are single frames. We use AdamW~\cite{adamw} with a learning rate of $10^{-4}$, a lower rate for DINOv3, and evaluate an exponential moving average of the weights. Training uses a batch of 64 on eight B200 GPUs, mostly at a 256\,px short side, with part of the batches at up to a 768\,px short side.

\noindent\textbf{Data sources.} RobotDLSS is trained on about 109M frames from about 47k scenes, with simulated and real data sampled equally. \emph{Real robot, humanoid, and object data:} DROID~\cite{droid}, Unitree datasets~\cite{unitreedatasets}, Open X-Embodiment~\cite{oxe}, ABC-130K~\cite{abc}, RoboMIND~\cite{robomind}, SO-100 community datasets~\cite{lerobot}, YCB-Video~\cite{ycbv}, uCO3D~\cite{uco3d}, Humanoid Everyday~\cite{humanoideveryday}, Sharpa Robotic Origami Challenge~\cite{sharpaorigami}, FurnitureBench~\cite{furniturebench}, ALOHA~\cite{aloha}, PH2D (humanoid sessions only)~\cite{ph2d}, Language-Table~\cite{langtable}, Unitree H1 (LeRobot)~\cite{lerobot}, GR00T-Teleop-GR1~\cite{gr00tn1_2025}, SharpaDex v1.0~\cite{sharpadex}, RH20T (scenes 1--10)~\cite{rh20t}, Galaxea Open-World~\cite{galaxea}, AgiBot World 2026 and Beta~\cite{agibot}, Fourier ActionNet~\cite{actionnet}, GraspNet-1Billion~\cite{graspnet}, and HOT3D~\cite{hot3d}. We add instance masks with SAM~2.1~\cite{sam2} and depth and normals with MoGe-2~\cite{moge2}. \emph{Multi-view captures:} DL3DV-10K~\cite{dl3dv}. \emph{Simulated scenes rendered by us:} MolmoSpaces~\cite{molmospaces} for AI2-THOR~\cite{ai2thor} objects, ProcTHOR~\cite{procthor} houses, and materials; Objaverse~\cite{objaverse} objects; Digital Twin Catalog~\cite{dtc} objects; robot and hand models (Franka, ALOHA, Unitree G1 and H1, and others) from MuJoCo Menagerie~\cite{menagerie2022github}; our own blocks and printed objects; CC0 materials and lighting from MatSynth~\cite{matsynth}, Poly Haven~\cite{polyhaven}, and ambientCG~\cite{ambientcg}; robot motions from the Unitree G1 datasets above; and procedural rope and cloth.

\input{tab/tab_mixture}
\noindent\textbf{Losses.} We compare the output with the target by an L1 loss and an LPIPS~\cite{lpips} loss, weighted 1 and 2. A temporal-difference loss compares the change between two output frames with the change between the target frames, after warping the earlier frame with the exact flow in simulation or with RAFT~\cite{teed2020raft} flow on real videos; it helps the model to render moving objects.

\section{Benchmark and Metrics}\label{app:bench}
\input{tab/tab_sets}
\paragraph{Franka recordings.} We recorded 20 episodes of a Franka FR3 with a Robotiq 2F-85 gripper that manipulates 12 everyday objects, seen by two static cameras and a wrist camera at 25 fps. The cameras are calibrated with a ChArUco board, with a reprojection error of 0.7--1.5 pixels; the objects are scanned with a phone and tracked in every frame; and the simulated robot follows the joint readings, so each real frame has a pixel-aligned simulated frame. The room behind the table is not modeled and is marked as in-fill in the source. The references are two frames of the empty table from the static cameras and 30 phone photos of the scene and the objects. From each episode and camera, we take two 48-frame clips, one from each half of the recording, which gives 120 clips.

\paragraph{Public datasets and held-out simulation.} The moving-object clips come from HouseCat6D~\cite{housecat6d}, PhoCaL~\cite{phocal}, and HOPE-Video~\cite{hope}, and the diverse robots from HRDexDB~\cite{hrdexdb} hands, DREAM~\cite{dream} arms, and a humanoid head camera; all are rendered with their meshes and poses. The held-out simulated pairs come from 175 scenes that are never used in training. Each pair renders the same frame twice, the source with a simpler renderer and the target with a more realistic one, in the order MuJoCo flat shading, MuJoCo textured, Filament, and Blender Cycles. In 285 pairs, the source and the target show the same scene and differ only in the renderer. In the other 195 pairs, the target is also rendered with different materials and lighting from the source (``new look'' in \cref{tab:sets}). No benchmark scene appears in the training or development data.

\paragraph{Baselines.} We follow one rule for all methods: every method receives the same simulated frames, the geometry channels that it can use, and the same ordered list of references, of which a method that reads $k$ references takes the first $k$. No method sees the target. We use the released weights and the settings recommended by the authors. Where a baseline failed with our first setup, we changed only its prompt, its choice of references, or its sampling settings, following the authors' documentation, and we kept a change only if it improved the baseline's scores on a few clips. The steps for the prompted baselines are as follows.
\begin{itemize}
\item \textit{Qwen-Image-Edit}~\cite{qwenimageedit2511}.
(1) The model reads three pictures: the simulated frame, the first reference that shows the whole scene, and a collage of the other references among the first three.
(2) The instruction asks to turn the first picture into a photo that looks like the other pictures; to keep exactly one robot, the one of the first picture in its pose; to fill the flat gray regions of the first picture from the other pictures; and to copy no robot, object, or layout from them.
(3) Its multi-image mode is built to merge the subjects of its inputs, so it pasted the robot of the reference photos into the output as a second robot, whatever the instruction said. We therefore erase the robot from the reference pictures, with its instance mask or a SAM~3~\cite{sam3} mask, dilated by 3\% and filled by inpainting~\cite{telea2004}. This step only removes pixels.
(4) We sample with the four-step Lightning setting at the default resolution of the model, $1344{\times}768$. The 40-step setting of the model card scored lower on the same clips.
\item \textit{Cosmos-Transfer2.5}~\cite{ali2025cosmospredict25}. We follow NVIDIA's sim-to-real recipe.
(1) Cosmos-Reason1~\cite{cosmosreason1} writes a caption of 120--180 words for each clip from the first, middle, and last simulated frames and the first three references, so that the caption names the layout, the motion, and the real colors and materials. It never reads the target.
(2) The control signal is the edge map of the simulated frames, which the recipe recommends for keeping structure and layout, and the first reference is the image input. On a few clips, we also tried depth control and the multi-control preset of the official example, and kept edge control, which had the best LPIPS.
(3) We sample with 35 steps and a guidance scale of 3 at the 480p setting.
(4) The license requires the safety filter to stay on. It refused a few clips even after two retries (\eg, 4 of the 120 Franka clips), and we exclude them from the scores of this method.
\item \textit{Cosmos3-Super}~\cite{nvidia2026cosmos3}. It reads the same captions, with depth and edge control and 8 steps. It takes no reference, because its only image input fixes the first frame of the video.
\item \textit{Nano Banana 2.1}~\cite{nanobanana21}. It is available only through a paid API, so we run it only on the frames of \cref{fig:compare}. (1) Gemini 3.1 Pro reads the simulated frame and the references, and writes an editing instruction that names the materials and colors and asks to keep the geometry. (2) Nano Banana 2.1 edits the simulated frame, given the instruction and the first eight references.
\item \textit{Other methods.} We re-implement ReBot~\cite{fang2025rebot} following its paper, with LaMa~\cite{lama} to inpaint the background. The remaining methods run with their default settings. Video models run on clips of their own length.
\end{itemize}

\paragraph{Temporal metrics.}
We use the warping error of Lai \etal~\cite{lai2018blind}, with the exact flow given by the depth and camera
poses of the pixel-aligned simulated frames instead of an estimated flow:
\begin{equation}\label{eq:ewarp}
E_\mathrm{warp}(y)=\frac{1}{\sum_t|\Omega_t|}\sum_{t=2}^{T}\sum_{p\in\Omega_t}\big|\,y_t(p)-\mathcal{W}_t(y_{t-1})(p)\,\big|,
\end{equation}
where $\Omega_t$ holds the pixels whose depth and instance agree after reprojection, without the robot. We report $R_\mathrm{warp}=E_\mathrm{warp}(\hat y)/E_\mathrm{warp}(y^\mathrm{gt})$: 1 means as stable as the real video, a larger value means flicker, and a much smaller value means over-smoothing. tLP~\cite{chu2020tecogan} is the mean of $|\mathrm{LPIPS}(\hat y_t,\hat y_{t-1})-\mathrm{LPIPS}(y_t,y_{t-1})|$ over time. FID compares every fifth output frame of the Franka recordings with the real frames of the same clips.

\paragraph{Notes on \cref{tab:main}.}
All numbers are computed on the whole image, and a merged column is the mean over its sources with equal weight (\cref{tab:sets}). Bold marks the best and underline the second-best method in each column; the simulated input is not ranked, and $R_\mathrm{warp}$ is ranked by $|\log R_\mathrm{warp}|$. tLP is reported $\times 10^{2}$. FPS counts output frames per second on one H100 GPU with batch size 1 and the input at a 256\,px short side. RoboRender~\cite{huang2026roborender} reads the depth video, the robot mask video, and a text prompt, so the appearance of its output comes from the text alone; we give it a neutral description of the scene. Its only image input is one optional picture for the first clip, which the network was trained to read as the last frame of the previous clip when it renders a long video. RoboRender + ref.\ is the same network with the same settings, where we place the first reference photo in this input, so that the method also sees the real scene. Its FPS is therefore that of RoboRender. Cosmos3-Super was timed with depth control only (its added edge control makes it slower), and its weights do not fit one H100, so it was timed on \nv{fpsCosmosGpus} H100 GPUs. A dash means that a method was not run on one of the column's sources: ReBot needs a static background image from the same camera, RoboRender accepts only videos, and Cosmos3-Super was run on the real Static and Motion sources only, for cost reasons. ReBot's FID uses the 80 static-camera clips only (ours: 96.2 on the same subset).

\paragraph{SIMPLER setup.} We keep the physics, tasks, and episodes of SIMPLER and replace only the image that the policy sees. The references are the inpainted real photo of the empty workspace that visual matching overlays, real close-ups of the task objects, and close-ups of the real robot arm. The background, which the simulator does not model, is marked as in-fill, and every frame is rendered in closed loop at a 512\,px short side.

\paragraph{Notes on \cref{fig:simpler}.}
MMRV, Pearson $r$ and MAE are means over the 9 tasks (5 Google Robot, 4 WidowX), and the fit slope and the bias are computed over all \nv{simCells} task--policy pairs. Every observation model runs the same \nv{simEpisodes} episodes; raw is the simulator's own image. Success rates are fractions between 0 and 1 in the plots; the bias, MAE and MMRV in the table are in success-rate points (percentage points). The five measures read as follows.
\begin{itemize}
\item \textit{Bias} is the mean \emph{signed} error, $\tfrac{1}{N}\sum_i (p^{\mathrm{sim}}_i - p^{\mathrm{real}}_i)$, where $p^{\mathrm{sim}}_i$ and $p^{\mathrm{real}}_i$ are the simulated and the real success rate of task--policy pair $i$, and $N$ is the number of pairs. Because the sign is kept, errors in opposite directions cancel, and the bias shows the systematic error of the simulation: a negative bias means that it underestimates the real success, and a positive bias that it overestimates. Visual matching reports a success rate that is 11.2 points below the real one on average, and RobotDLSS one that is 3.4 points below. We attribute this underestimate to the visual gap: the policies are trained on real images, and they succeed less often on images that look different.
\item \textit{MAE} is the mean \emph{unsigned} error, \mbox{$\tfrac{1}{N}\sum_i |p^{\mathrm{sim}}_i - p^{\mathrm{real}}_i|$}, that is, the mean absolute error. Because the sign is dropped, nothing cancels, and the MAE shows how far a single simulated success rate is from the real one, in either direction. With visual matching, the simulated success rate of a policy is off by 12.5 points on average, and with RobotDLSS by 9.5. Of the \nv{simCells} pairs, RobotDLSS is closer to the real success rate in \nv{simCellsOursCloser}, visual matching in \nv{simCellsVmCloser}, and \nv{simCellsTie} are tied.
\item \textit{Bias and MAE together} tell what kind of error remains. Over the same pairs, the size of the bias cannot exceed the MAE. If the two are close, almost all of the error is a shift in one direction; if the bias is much smaller, the error is mostly scatter around the real value. Over the \nv{simCells} pairs, visual matching has a bias of $-11.2$ and an MAE of 13.6 points: 25 pairs lie below the real success rate and only 6 above, so its error is almost entirely an underestimate. RobotDLSS has a bias of $-3.4$ and an MAE of 10.1 points, with 18 pairs below and 11 above: most of the systematic underestimate is gone, and the remaining error is scatter in both directions. This is also why the bias improves more than the MAE: errors in opposite directions cancel in the bias, but they all count in the MAE. (The MAE in the table is the mean over the tasks, which gives 12.5 and 9.5 points.)
\item \textit{Fit slope} tells how much of a real difference between two policies remains in simulation. With a slope of \nv{simSlopeVm}, a policy that is 10 points better on the real robot looks only about 7 points better in simulation; with \nv{simSlopeOurs}, it looks about 8 points better. A slope below 1 compresses the gaps between policies.
\item \textit{Pearson $r$} tells whether, within a task, the policies with a higher real success rate also have a higher simulated one; 1 is a perfect linear relation.
\item \textit{MMRV}, the Mean Maximum Rank Violation~\cite{li2024simpler}, measures how much the simulated success rates misrank the policies relative to the real ones, and it weights each ranking error by how much it costs. When the simulation orders two policies wrongly, the violation is the gap between their real success rates; MMRV takes the largest violation of each policy and averages over the policies. A value of 4.5 thus means that the policies which RobotDLSS orders wrongly differ by only about 4.5 points on the real robot, that is, they are nearly tied in reality. The same gap is 5.2 points for visual matching and 7.3 for the raw image, so RobotDLSS lowers the ranking error by 13\% and 38\%.
\end{itemize}
In short, RobotDLSS obtains the best value of all five measures: it orders the policies most reliably, and its success rates are much closer to the real ones, since the underestimate falls from 11.2 to 3.4 points. Unlike visual matching, it needs no hand tuning for each environment.

\section{Real-Robot Experiments}\label{app:realrobot}
\input{tab/tab_progress}
\paragraph{Hardware and software.} All real-robot experiments, including the Franka recordings of the benchmark (\cref{app:bench}), use a Franka FR3 arm with a Robotiq 2F-85 gripper. The wrist camera is a ZED Mini, and the front camera and all other static cameras are ZED 2 cameras; all record at 720p. The robot and the cameras are controlled with Robot~Control~Stack~(RCS)~\cite{julg2026rcs} at 25\,Hz. The policies run behind the VLAgents policy server~\cite{julg2026vlagents}, which receives the camera images, resized to $640{\times}360$, and the robot state from RCS and returns the next actions. The same setup serves Diffusion Policy, $\pi_{0.5}$, and MolmoBot.

\paragraph{Sim-to-real for proprioception at deployment.} In addition to using our RobotDLSS to reduce the visual sim-to-real gap, we adopt the following practice to reduce the sim-to-real gap on proprioception to better deploy our sim-trained policies in real world. Note that all policies share the same sim-to-real setup on proprioception and the only difference among them is from visual gap. 
\begin{enumerate}
    \item  \textbf{Gripper value remapping.} We transfer joint angles to the real robot without correction, but not the gripper state. In simulation, the PD-controlled gripper holds a 4\,cm block at a constant
  $0.50$\,rad. On the real Robotiq~2F-85, which closes with a fixed 50\,N grip, we measure $0.37$--$0.44$\,rad, a range
  that simulation only passes through during a closing transient. When we feed the raw reading, the diffusion policies
  open the gripper at the start of every rotate chunk after the grasp: they release and re-grasp the block and never
  turn it. We attribute this to the diffusion policy mistakes the real gripper state as ``not yet grasped''. We therefore remap the gripper reading with piecewise-linear map for rotate task when using diffusion policies. For other tasks, we use the raw gripper reading in closed loop. $\pi_{0.5}$ and MolmoBot are insensitive
  to the gripper value, and we use no remapping for them.

 \item \textbf{Gripper timing.} In block manipulation, our simulated gripper closes in $\sim 0.3\,\mathrm{s}$, whereas the real gripper closes much more slowly. As a result, real observations capture a half-closed gripper that is out of distribution for the policies. We therefore use blocking closure for the block policies during deployment in block manipulation: first close the gripper, then move the arm.

Interestingly, for MolmoBot, the simulation closes the gripper slowly while the arm moves. We therefore align real deployment by allowing a half-closed gripper, which yields better results. In MolmoBot, using blocking closure significantly degrades performance (for both the baseline and RobotDLSS) due to this sim-to-real misalignment.

 \item \textbf{Joint stiffness.} With the real robot's default gains ($K_p{=}100$, 5\,Nm torque limit), we observe the arm
  trailing its targets by 3-4 control steps. This delay is not observed in simulation. To reduce this, we switch to stiffer gains ($K_p{=}300$ on joints 1-4, down to 50 on
  joint 7), which cut the median tracking error of most joints to $0.003$\,rad. Note that the wrist still lags by up to $0.18$\,rad
  (95th percentile) during fast motions.

 \item \textbf{Velocity limit.} A default safety practice on real robot is to clip every joint target to a maximum step from the measured joint
  positions. However, for example, a limit of $0.087$\,rad ($5^\circ$) per 40\,ms step clips many steps during fast wrist motions, which does not happen in simulation. We raise
  it to $0.2$\,rad per step, after which only ${\sim}2$ of 227 steps are clipped.

   \item \textbf{Tracking lag.} The joint impedance controller damps the measured velocity and has no velocity
  feed-forward tracking, so a moving target trails by $K_d/K_p\cdot\dot q$ ($0.12$-$0.2$\,s). At 15\,Hz, we measure a lag of
  ${\sim}3.5$ steps on the real arm, against 0.5--1.1 in MolmoBot's simulated demonstrations. Because each chunk is
  planned from these lagging joint readings, the arm moves in a stop-and-go pattern at chunk switches; we mitigate this
  by cross interpolating 5 steps between consecutive chunks. A better approach is to add a velocity feed-forward term to the controller, i.e., use $K_d(\dot q^* - \dot q)$ instead of $K_d\dot q$. However, we omit this term because the data generated in simulation uses the latter controller implementation.

 \item \textbf{Contact compliance.} With the default collision reflex (10\,N\,/\,10\,Nm during motion), the arm stops
  while pushing a block to flip it (9.3\,N). We raise all collision thresholds to 100 (N for Cartesian forces, Nm for
  joint torques), after which the flip completes (up to 15.8\,N contact).

\end{enumerate}

\paragraph{Progress score.}\label{app:progress} Besides the success rate, we report a progress score, which also credits the stages that an episode completes before it fails. Each task is split into ordered stages, listed in \cref{tab:progress}. The score of an episode is the number of consecutive stages that it reaches, divided by the number of stages of the task, and a successful episode counts as all stages. We report the mean over the episodes in percent. The last stage of every task is the operator's success label. All other stages are detected automatically from the recorded joint positions, gripper reading, and contact force of the robot, without tracking the objects.

\subsection{Block Tasks}\label{app:blocks}
\input{tab/real_full_table}
\input{tab/real_regrasp_table}
\input{fig/fig_regrasp}
\input{fig/fig_failures}
\paragraph{Training data.} The demonstrations are generated in Isaac Sim with motion planning, for a Franka FR3 with a Robotiq 2F-85 gripper and front and wrist cameras, 1{,}000 per task. The three training sets share the same demonstrations, actions, networks, and training steps, and differ only in their images. Ray tracing (RT) re-renders every demonstration with Blender Cycles; texture swap~\cite{tobin2017domain,deng2025graspvla,chen2025robotwin2} adds random background and table textures, color jitter, crops, blur, and noise during training; and RobotDLSS renders the demonstrations with reference photos of the real workspace and robot, with the same augmentation as texture swap. Diffusion Policy trains one policy per task, and $\pi_{0.5}$ is fine-tuned as one model for all tasks, with the task as a language prompt.

\paragraph{Protocol.} Every episode starts from the home pose, and the operator labels it as a success or a failure. Stack has three final tower heights, with 10 episodes each; flip has four directions, with 4 episodes each; and rotate has two directions, with 8 episodes each. The policies are run on the same robot, in the same scene, and by the same operator. The progress score uses the stages of \cref{tab:progress}.

\paragraph{Notes on \cref{tab:real_robot}.}
The progress score is defined in \cref{tab:progress}. The simulation success rate is measured over 50 episodes per task with each policy's own training renderer. Stack and pick-and-place have 30 real runs per setting, and flip and rotate have 16. \Cref{tab:real_robot_full} adds the real successes per task instruction. Bold marks the best real result per task and policy class.

\paragraph{Regrasping.} With RobotDLSS data, $\pi_{0.5}$ is not the best first-attempt grasper on stack, but it is the best at recovering (\cref{tab:regrasp,fig:regrasp}). After a missed grasp, it lifts the open gripper by several centimeters, re-aims, and descends again, while the policy trained with texture swap closes again close to where it missed. We do not observe the same recovery ability from the $\pi_{0.5}$ trained with raytracing and texture swap data. Diffusion Policy rarely re-opens the gripper after a miss; as operators often stopped these episodes shortly after the miss, we do not compare its recovery further.

\paragraph{Failure patterns.} \Cref{fig:failures_a,fig:failures_b} show the most common failures. Diffusion Policy often carries an empty gripper toward the tower after a missed grasp; policies trained on ray-traced data often fail to localize the block; blocks are sometimes released off the tower axis; on flip, closing the gripper too low grasps the block instead of pressing it; and on rotate, the wrist sometimes turns although the grasp missed. The last two patterns show that the policies do not always react to the gripper state.

\subsection{MolmoBot Pick-and-Place}\label{app:molmobot}
\input{tab/molmobot_table}
\input{fig/fig_molmobot}
\paragraph{Training data.} MolmoBot~\cite{deshpande2026molmobot} is a vision-language-action model trained on pick-and-place episodes simulated in MolmoSpaces~\cite{molmospaces}. We use the Franka pick-and-place subset of its public training data, about 540k episodes of a Franka arm with a Robotiq gripper in the hardware setup of DROID~\cite{droid}; the episodes are simulated and are not the real DROID recordings. The data are released with pre-rendered videos, and we download the episodes with the videos of one external camera and the wrist camera. We train MolmoBot twice with the same recipe and schedule, once on the downloaded videos as released and once on the same frames re-rendered by RobotDLSS, so the two policies differ only in their training images. To re-render a frame, we replay the recorded episode in MolmoSpaces, which gives the geometry of every frame. For the re-rendering, every episode gets two appearances (\cref{fig:molmobot_data}), and we render every second frame. The references of an appearance are generated. We render the first step of the episode from three scene cameras and from close-up cameras at the task objects, and FLUX.2 [klein]~\cite{bfl2026fluxklein} edits these renders into photographs, following a random description of the table surface, the walls, the floor, and the lighting. A photo of a real Franka arm is added as the reference for the robot. The table, the background, and the objects of the test scene do not appear in any reference.

\paragraph{Protocol.} We use the same Franka FR3, gripper, and cameras as for the block tasks. Six objects (a red cube, a banana, a red apple, an orange clamp, a plastic lemon, and a baseball) and two bowls (brown and white) lie on the table in every run, and the instruction names one object and one bowl in MolmoBot's training template. Each object is the target of five runs, split between the two bowls, with a new layout for every run. Every layout is run with both policies back to back, which gives 30 paired runs. An episode ends after 40\,s, and the operator labels it as a success if the named object ends in or on the named bowl. The progress score uses the six pick-and-place stages of \cref{tab:progress}.

\paragraph{Results.} \Cref{tab:molmobot} lists the results. The policy trained on RobotDLSS data succeeds in 19 of 30 runs (63\%), against 14 of 30 (47\%) for the policy trained on simulator renders. Of the 30 pairs, both policies succeed in 12, only the first in 7, only the second in 2, and neither in 9. The largest difference is on the banana, with 5 of 5 successes against 1 of 5.

\paragraph{Failure analysis.} We assign one primary cause to every failure, from the arm and gripper recordings and the videos (\cref{fig:molmobot_failures}). Two causes are shared by both policies. (1) Targets too far away, with 6 failures for RobotDLSS data and 5 for simulator renders: when the named object lies far from the robot, the policies do not move or go for a closer object. (2) Unstable grasps, with 5 and 6 failures: the fingers reach the baseball, the plastic lemon, or the flat clamp, but the object slips out. The remaining five failures are decision errors, and all of them belong to the policy trained on simulator renders. It does not move when an object of the target's color already lies in the named bowl (2 runs), it swings the held object between the two bowls without releasing it (2 runs), and it places the object in the other bowl (1 run). On the same five layouts, the policy trained on RobotDLSS data succeeds. Once this policy carries an object, it places it in the named bowl in all 19 runs, against 14 of 17 for the other policy.

\section{Ablations}\label{sec:ablation}
\input{tab/tab_abl_train}
\input{tab/tab_abl_infer}
We ablate the training recipe and the model's inputs. A training ablation needs a full retraining, so each row of
\cref{tab:abl_train} retrains the model from the same pretrained initialization for 8{,}000 steps at a 256\,px short side
and is compared with the full recipe trained the same way. Because two training runs never agree exactly, we also
retrain the full recipe with a different data order: this \emph{noise floor} shows how large a difference must be to
count as an effect. The inference ablations (\cref{tab:abl_infer}) change only what the final model is given.

\paragraph{Instance binding.} This metric tests whether each object takes its color from its own references. It uses
held-out simulated scenes in which two objects exchange their colors in the references and in the target, while the
source keeps the old colors, and the references come only from other cameras. Instance binding is the share of objects
whose rendered color is closer to their own new color than to their partner's.

\paragraph{Training data.} Simulated pairs are the base of the recipe: without them, the model changes by
$\nv{ablS3SimPsnr}$\,dB on simulated targets, $\nv{ablS3XvVis}$\,dB in cross-view in-fill and $\nv{ablS3InstBxvSwap}$
points in instance binding, while its FID does not change; the outputs still look like photos, but the mapping from the
simulator to them is not learned. Real data gives the outputs their realism: with simulated pairs only, real LPIPS
changes by $\nv{ablNoRealRealLpips}$ and FID by $\nv{ablNoRealFid120}$, the largest changes in both columns. The
simulated test sets do not suffer and even improve slightly ($\nv{ablNoRealSimPsnr}$\,dB on simulated targets,
$\nv{ablNoRealXvVis}$\,dB in cross-view in-fill, and $\nv{ablNoRealInstBxvSwap}$ points in instance binding), which
is consistent with all training steps going to simulated data. The two sources are therefore complementary:
simulated pairs teach the mapping and the binding, and real data closes the gap to real photos. Without sim-like
augmentation, the real photos are still used, but each source is
the photo itself with one to three random color shifts and degradations, such as blur, noise, or compression. FID then
changes by $\nv{ablS2Fid120}$ and real LPIPS by $\nv{ablS2RealLpips}$, while fidelity and instance binding barely move. Joint
recoloring makes the model read colors from the references: without it, instance binding changes by $\nv{ablS1InstBxvSwap}$
points.

\paragraph{Attention scores.} The instance score binds colors to the right objects: without it, instance binding changes by
$\nv{ablS4InstBxvSwap}$ points. The ray score carries content across cameras: without it, cross-view in-fill changes by
$\nv{ablS5XvVis}$\,dB and instance binding by $\nv{ablS5InstBxvSwap}$ points.

\paragraph{Test-time inputs.} The references carry the appearance (\cref{tab:abl_infer}). Every reference that is
removed costs quality: with one reference, simulated targets change by $\nv{infDZ4k1SimPsnr}$\,dB, and with none by
$\nv{infDZ4k0SimPsnr}$\,dB. References of another scene are worse than none ($\nv{infDZ7wrongSimPsnr}$\,dB), so the
model does not fall back on a memorized style. Without temporal context, the per-frame quality hardly changes (LPIPS
$\nv{infDZ5RealLpips}$), but $R_\mathrm{warp}$ rises from \nv{infRwarpZ0} to \nv{infRwarpZ5}.

\paragraph{Notes on \cref{tab:abl_train,tab:abl_infer}.}
Every training ablation is retrained in the same shorter setting, so its numbers are comparable with each other but not with \cref{tab:main}. Grey marks a change whose 95\% paired interval includes zero; \nv{ablColorNote}. In \cref{tab:abl_infer}, the weights are unchanged, results with $K$ references are the mean of three random subsets, and wrong-scene references come from another scene. Every change raises the warping error (\cref{eq:ewarp}) on both test sets, and a rise in $R_\mathrm{warp}$ means more flicker and counts as worse.

\section{Limitations}\label{app:limits} 

Based on our experience using RobotDLSS, we summarize the following limitations:

\begin{itemize}
\item \textit{Temporal Stability.} As in Tab.~\ref{tab:main}, RobotDLSS falls behind the video-based models for temporal consistency. Empirically, we find its renders can occasionally drift over hundreds of frames, most often in in-filled background regions when there are insufficient reference views or inpainting finegrained small texts to flat surfaces. Although RobotDLSS does not achieve the same level of temporal consistency as video generation models, we believe it still provides substantial value for robot learning, since current robotic policies and VLAs have only short-term memory. Moreover, color or brightness drift occurs mainly in background regions and therefore does not affect manipulation performance.

\item \textit{Speed.} The model runs below video frame rate, which is not fast enough or requires lots of rendering computation for on-policy reinforcement learning.

\item \textit{Controllability.} RobotDLSS may fail to render objects with a desired appearance when their reference images differ substantially from their simulated source appearance. However, we find that painting the simulated objects in a neutral gray color to remove all prior appearance greatly improves controllability: the model is more willing to restyle the objects based on the reference images while preserving their geometry.
\end{itemize}


%% file: tab/numbers_suppl.tex
\expandafter\def\csname n@fpsEvalModelRA\endcsname{13.4}
\expandafter\def\csname n@fpsDeployPsnrGap\endcsname{0.15}
\expandafter\def\csname n@refEncodeMs\endcsname{30}
\expandafter\def\csname n@ablNoRealRealLpips\endcsname{+3.35}
\expandafter\def\csname n@ablNoRealFid120\endcsname{+12.8}
\expandafter\def\csname n@ablNoRealSimPsnr\endcsname{+0.49}
\expandafter\def\csname n@ablNoRealXvVis\endcsname{+1.33}
\expandafter\def\csname n@ablNoRealInstBxvSwap\endcsname{+6.0}

%% file: tab/tab_mixture.tex
\begin{table}[t]
\centering\footnotesize
\setlength{\tabcolsep}{4pt}
\begin{tabular}{@{}lrrr@{}}
\toprule
Group & Share & Datasets & Frames \\
\midrule
\multicolumn{4}{@{}l}{\textit{Simulated}} \\
Robot scenes (houses, tabletops) & 18.6\% & 13 & 92.7M \\
Block worlds & 19.2\% & 3 & 4.2M \\
Rope and cloth & 1.8\% & 2 & 1.2M \\
\midrule
\multicolumn{4}{@{}l}{\textit{Simulated and real}} \\
Humanoids, dexterous hands & 18.5\% & 11 & 3.0M \\
\midrule
\multicolumn{4}{@{}l}{\textit{Real}} \\
Robot photos (sim-like aug.) & 25.0\% & 12 & 4.9M \\
Robot videos (temporal losses) & 7.9\% & 2 & 0.1M \\
Multi-view captures & 5.8\% & 4 & 2.9M \\
Real objects with mesh renders & 3.2\% & 4 & 0.05M \\
\midrule
Total & 100\% & 51 & 109M \\
\bottomrule
\end{tabular}
\caption{\textbf{Training data.} Share of training samples, number of datasets, and camera frames (all cameras and all
renders) per group. The data cover about 47k scenes, and simulated and real samples are drawn equally overall.}
\label{tab:mixture}
\end{table}

%% file: tab/tab_sets.tex
\begin{table}[t]
\centering\scriptsize
\setlength{\tabcolsep}{2.6pt}
\renewcommand{\arraystretch}{1.12}
\begin{tabular}{@{}l >{\raggedright\arraybackslash}p{4.3cm} r@{}}
\toprule
Column & Data (equal weight) & Size \\
\midrule
\multicolumn{3}{@{}l}{\textit{Real target}} \\
Static & Franka recordings: front and side cameras & 80 clips / 3{,}840 fr. \\
Motion & Franka recordings: wrist camera \textbar{} moving objects: HouseCat6D~\cite{housecat6d}, PhoCaL~\cite{phocal}, HOPE-Video~\cite{hope} & \makecell[r]{40 clips / 1{,}920 fr.\\24 clips / 841 fr.} \\
Diverse robots & Dexterous hands (HRDexDB~\cite{hrdexdb}), robot arms (DREAM~\cite{dream}), and a humanoid head camera & 15 clips / 1{,}293 fr. \\
\midrule
\multicolumn{3}{@{}l}{\textit{Sim target}} \\
Held-out sim & 175 scenes held out from training, 8 robot types; each pair renders the same frame twice, source $\to$ target: & 480 pairs / 891 views \\
 & \quad MuJoCo $\to$ Filament & 214 pairs \\
 & \quad MuJoCo flat $\to$ MuJoCo textured & 46 pairs \\
 & \quad MuJoCo or Filament $\to$ Blender Cycles & 25 pairs \\
 & \quad MuJoCo textured $\to$ Filament, new look & 195 pairs \\
\midrule
\multicolumn{3}{@{}l}{\textit{Background in-fill}} \\
Same view & Franka recordings; the references include the empty table seen by the same camera & 40 clips / 960 fr. \\
Cross view & Franka recordings: references from the other static camera only \textbar{} held-out sim: references from other cameras only & \makecell[r]{40 clips / 960 fr.\\80 scenes / 128 views} \\
\midrule
\multicolumn{3}{@{}l}{\textit{Temporal consistency}} \\
Static camera & Franka recordings: front and side cameras \textbar{} simulated rollouts of 8 task families & \makecell[r]{80 clips\\24 clips / 768 fr.} \\
Moving camera & Franka recordings: wrist camera \textbar{} moving objects \textbar{} simulated wrist, head, and hand-held cameras & \makecell[r]{40 clips \textbar{} 24 clips\\26 clips / 822 fr.} \\
\midrule
FID & Franka recordings: all 120 clips, every 5th frame & 1{,}152 fr. \\
\bottomrule
\end{tabular}
\caption{\textbf{Evaluation data of \cref{tab:main}.} Each column of \cref{tab:main} averages its data sources with equal
weight; ``\textbar'' separates the sources. New look: the target has new materials and lights. Each Franka clip has 48 frames (24 for in-fill); fr.: frames. No scene,
environment, or recording of these sets is used for training or for selecting checkpoints.}
\label{tab:sets}
\end{table}

%% file: tab/tab_progress.tex
\begin{table}[t]
\centering
\footnotesize
\setlength{\tabcolsep}{4pt}
\begin{tabular}{@{}l@{\hspace{7pt}}p{6.35cm}@{}}
\toprule
Task & Stages, in order \\
\midrule
Stack (7) & \textit{Reach}: the open gripper is at grasp height within 7.5\,cm of a block. \textit{Grasp}: it closes on a block and keeps it for 0.5\,s. \textit{Lift}: the block rises by 3\,cm. \textit{Transport}: it moves 8\,cm horizontally. \textit{Place}: it is lowered to within 3\,cm of the tower top. \textit{Release}: the gripper opens with the block on the tower. \textit{Stacked}: success. \\
\addlinespace[2pt]
Flip (5) & \textit{Reach}: the gripper is lowered over the block, within 5\,cm of its center. \textit{Close}: it closes fully above the block. \textit{Contact}: it presses on the top face with at least 5\,N. \textit{Tip}: it sinks 1.5\,cm below the contact height as the block tips. \textit{Flipped}: success. \\
\addlinespace[2pt]
Rotate (4) & \textit{Reach} and \textit{Grasp}: as for stack. \textit{Turn}: the wrist turns by at least 45$^\circ$ in the instructed direction with the closed gripper at the block. \textit{Rotated}: success. \\
\addlinespace[2pt]
\makecell[tl]{Pick and\\place (6)} & \textit{Grasp attempt}: the policy closes the gripper. \textit{Grasped}: the fingers stop on an object for 0.4\,s. \textit{Lifted}: the object rises by 5\,cm. \textit{Carried}: it moves 10\,cm horizontally. \textit{Released}: the gripper opens after carrying. \textit{Placed}: success. \\
\bottomrule
\end{tabular}
\caption{\textbf{Stages of the progress score.} The number of stages of each task is given in parentheses. The last stage is the operator's success label; the others are detected from the robot's motion, the gripper reading, and the contact force.}
\label{tab:progress}
\end{table}

%% file: tab/real_full_table.tex
\begin{table}[t]
\centering
\footnotesize
\setlength{\tabcolsep}{3.8pt}
\begin{tabular}{@{}l@{\hspace{4pt}}lcccc@{}}
\toprule
 & & \textcolor{gray}{Sim} & \multicolumn{2}{c}{Real} & Real successes \\
\cmidrule(lr{3pt}){3-3}\cmidrule(lr{3pt}){4-5}\cmidrule(l{3pt}){6-6}
Policy & Training data & \textcolor{gray}{SR} & SR & Prog. & per instruction \\
\midrule
\multicolumn{5}{@{}l}{\textit{Stack} \scriptsize(real $n{=}30$)} & \scriptsize H2\,/\,H3\,/\,H4, of 10 \\
\multirow{3}{*}{DP} & RT & \textcolor{gray}{90} & 0 & 7 & 0/0/0 \\
 & RT + Texture Swap & \textcolor{gray}{82} & 7 & 30 & 2/0/0 \\
 & \cellcolor{oursbg}RobotDLSS (Ours) & \cellcolor{oursbg}\textcolor{gray}{80} & \cellcolor{oursbg}\textbf{20} & \cellcolor{oursbg}\textbf{57} & \multicolumn{1}{>{\columncolor{oursbg}[\tabcolsep][0pt]}c@{}}{4/2/0} \\
\cmidrule(l){2-6}
\multirow{3}{*}{$\pi_{0.5}$} & RT & \textcolor{gray}{98} & 40 & 60 & 3/6/3 \\
 & RT + Texture Swap & \textcolor{gray}{96} & 63 & 77 & 7/7/5 \\
 & \cellcolor{oursbg}RobotDLSS (Ours) & \cellcolor{oursbg}\textcolor{gray}{94} & \cellcolor{oursbg}\textbf{77} & \cellcolor{oursbg}\textbf{82} & \multicolumn{1}{>{\columncolor{oursbg}[\tabcolsep][0pt]}c@{}}{9/7/7} \\
\midrule
\multicolumn{5}{@{}l}{\textit{Flip} \scriptsize(real $n{=}16$)} & \scriptsize B\,/\,F\,/\,L\,/\,R, of 4 \\
\multirow{3}{*}{DP} & RT & \textcolor{gray}{84} & 19 & 28 & 1/0/1/1 \\
 & RT + Texture Swap & \textcolor{gray}{82} & 56 & 80 & 4/2/2/1 \\
 & \cellcolor{oursbg}RobotDLSS (Ours) & \cellcolor{oursbg}\textcolor{gray}{82} & \cellcolor{oursbg}\textbf{81} & \cellcolor{oursbg}\textbf{89} & \multicolumn{1}{>{\columncolor{oursbg}[\tabcolsep][0pt]}c@{}}{3/4/3/3} \\
\cmidrule(l){2-6}
\multirow{3}{*}{$\pi_{0.5}$} & RT & \textcolor{gray}{70} & 19 & 52 & 2/0/0/1 \\
 & RT + Texture Swap & \textcolor{gray}{68} & 56 & \textbf{79} & 3/1/4/1 \\
 & \cellcolor{oursbg}RobotDLSS (Ours) & \cellcolor{oursbg}\textcolor{gray}{68} & \cellcolor{oursbg}\textbf{69} & \cellcolor{oursbg}78 & \multicolumn{1}{>{\columncolor{oursbg}[\tabcolsep][0pt]}c@{}}{4/3/3/1} \\
\midrule
\multicolumn{5}{@{}l}{\textit{Rotate} \scriptsize(real $n{=}16$)} & \scriptsize CCW\,/\,CW, of 8 \\
\multirow{3}{*}{DP} & RT & \textcolor{gray}{100} & 31 & 36 & 4/1 \\
 & RT + Texture Swap & \textcolor{gray}{90} & 69 & 77 & 6/5 \\
 & \cellcolor{oursbg}RobotDLSS (Ours) & \cellcolor{oursbg}\textcolor{gray}{88} & \cellcolor{oursbg}\textbf{81} & \cellcolor{oursbg}\textbf{83} & \multicolumn{1}{>{\columncolor{oursbg}[\tabcolsep][0pt]}c@{}}{8/5} \\
\cmidrule(l){2-6}
\multirow{3}{*}{$\pi_{0.5}$} & RT & \textcolor{gray}{100} & 50 & 61 & 5/3 \\
 & RT + Texture Swap & \textcolor{gray}{100} & 75 & 80 & 6/6 \\
 & \cellcolor{oursbg}RobotDLSS (Ours) & \cellcolor{oursbg}\textcolor{gray}{100} & \cellcolor{oursbg}\textbf{94} & \cellcolor{oursbg}\textbf{95} & \multicolumn{1}{>{\columncolor{oursbg}[\tabcolsep][0pt]}c@{}}{7/8} \\
\bottomrule
\end{tabular}
\caption{\textbf{Block tasks on the real Franka FR3, with the successes per instruction.} Same runs as \cref{tab:real_robot}. Stack is run for three tower heights (H2, H3, H4), flip for four directions (back, front, left, right), and rotate for two directions (counter-clockwise, clockwise).}
\label{tab:real_robot_full}
\end{table}

%% file: tab/real_regrasp_table.tex
\begin{table}[t]
\centering
\footnotesize
\setlength{\tabcolsep}{3pt}
\begin{tabular}{@{}l@{\hspace{6pt}}cccc@{}}
\toprule
 & \makecell{Solved in\\one try} & \makecell{Recovered\\after a miss} & \makecell{Regrasp\\within 2\,s} & \makecell{Regrasp\\succeeds} \\
$\pi_{0.5}$ training data & \scriptsize\color{gray}\makecell{solved\,/\\episodes} & \scriptsize\color{gray}\makecell{solved\,/\\had a miss} & \scriptsize\color{gray}\makecell{regrasps\,/\\misses} & \scriptsize\color{gray}\makecell{held a block\,/\\regrasps} \\
\midrule
RT & 11/30 & 1/14 & 12/19 & 3/12 \\
RT + Texture Swap & 18/30 & 1/11 & 15/19 & 3/16 \\
RobotDLSS (Ours) & 14/30 & \textbf{9/15} & \textbf{23/29} & \textbf{10/25} \\
\bottomrule
\end{tabular}
\caption{Regrasping of $\pi_{0.5}$ on the stack task (30 real episodes per policy). Each cell is a count out of a total (named in grey under the column). Solved in one try: episodes solved with the first grasp, out of all episodes. Recovered after a miss: episodes that succeeded after at least one missed grasp, out of the episodes that had a missed grasp. Regrasp within 2\,s: missed grasps (misses) that the policy followed with a new grasp attempt within 2\,s, out of the missed grasps observed for at least 2\,s. Regrasp succeeds: regrasps that pick up and hold a block, out of all regrasps. }
\label{tab:regrasp}
\end{table}

%% file: fig/fig_regrasp.tex
\begin{figure*}[t]
\centering
\includegraphics[width=\textwidth]{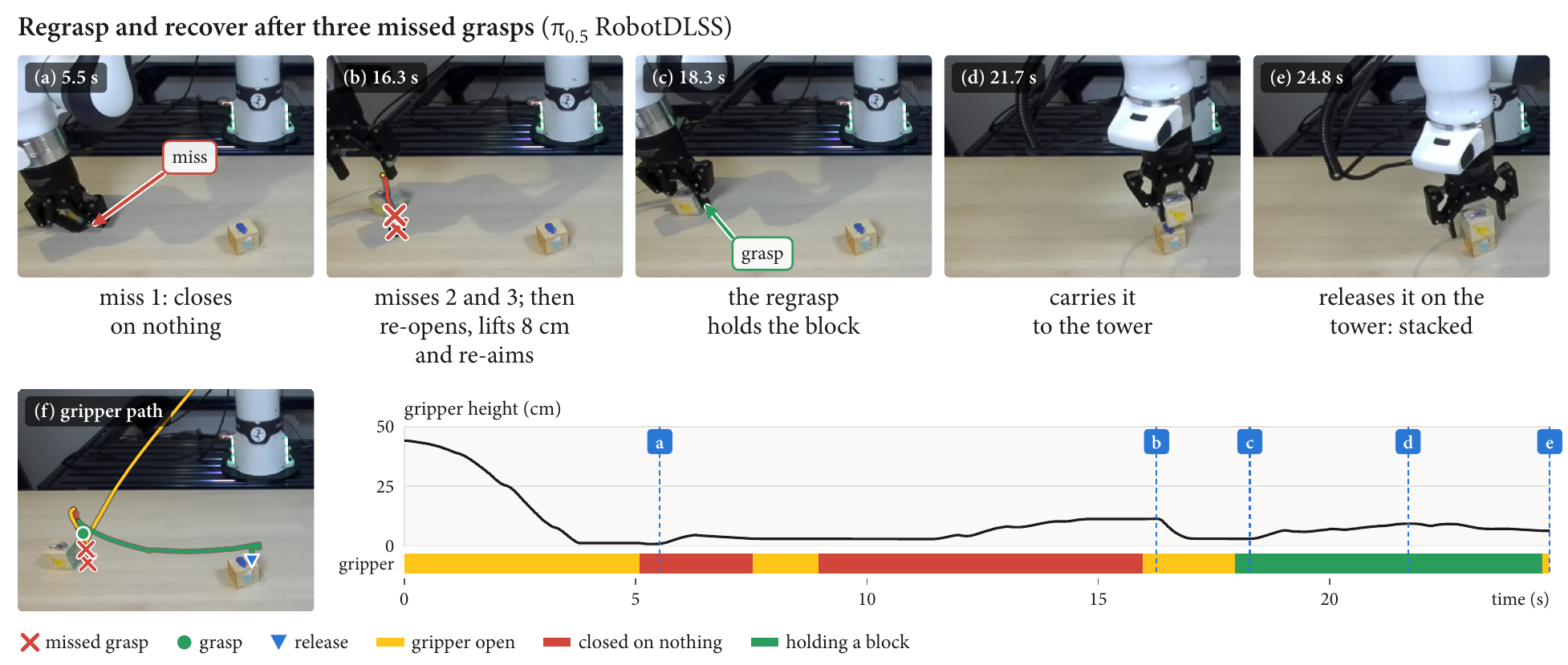}
\caption{\textbf{Demonstration of regrasping after missed grasps.} $\pi_{0.5}$ trained on RobotDLSS data, stack task: the gripper closes
on nothing three times (a, b), re-opens, lifts, re-aims, grasps the block (c), carries it to the tower (d) and stacks it
(e). (f) Gripper path of the whole episode. Bottom: gripper height and state over time; letters mark the keyframes.}
\label{fig:regrasp}
\end{figure*}

%% file: fig/fig_failures.tex
\begin{figure*}[p]
\centering
\includegraphics[width=\textwidth]{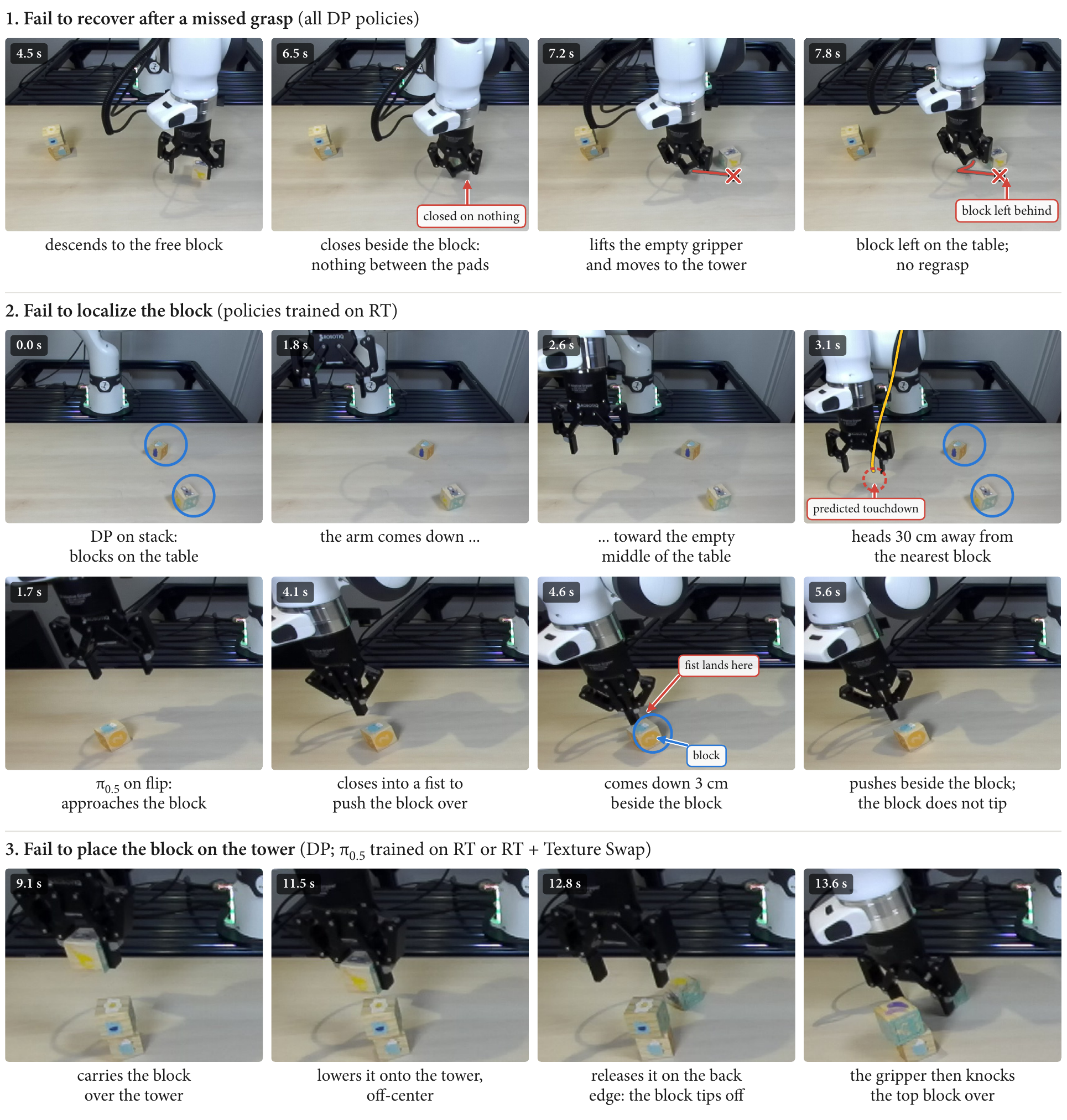}
\caption{\textbf{Real-robot failure patterns (1--3).} (1) No recovery after a missed grasp (DP): the gripper closes beside
the block and carries the empty gripper toward the tower. (2) Failure to localize the block (policies trained on
ray-traced data). (3) Placement off the tower: the block is released over the back edge and tips off.}
\label{fig:failures_a}
\end{figure*}
\begin{figure*}[p]
\centering
\includegraphics[width=\textwidth]{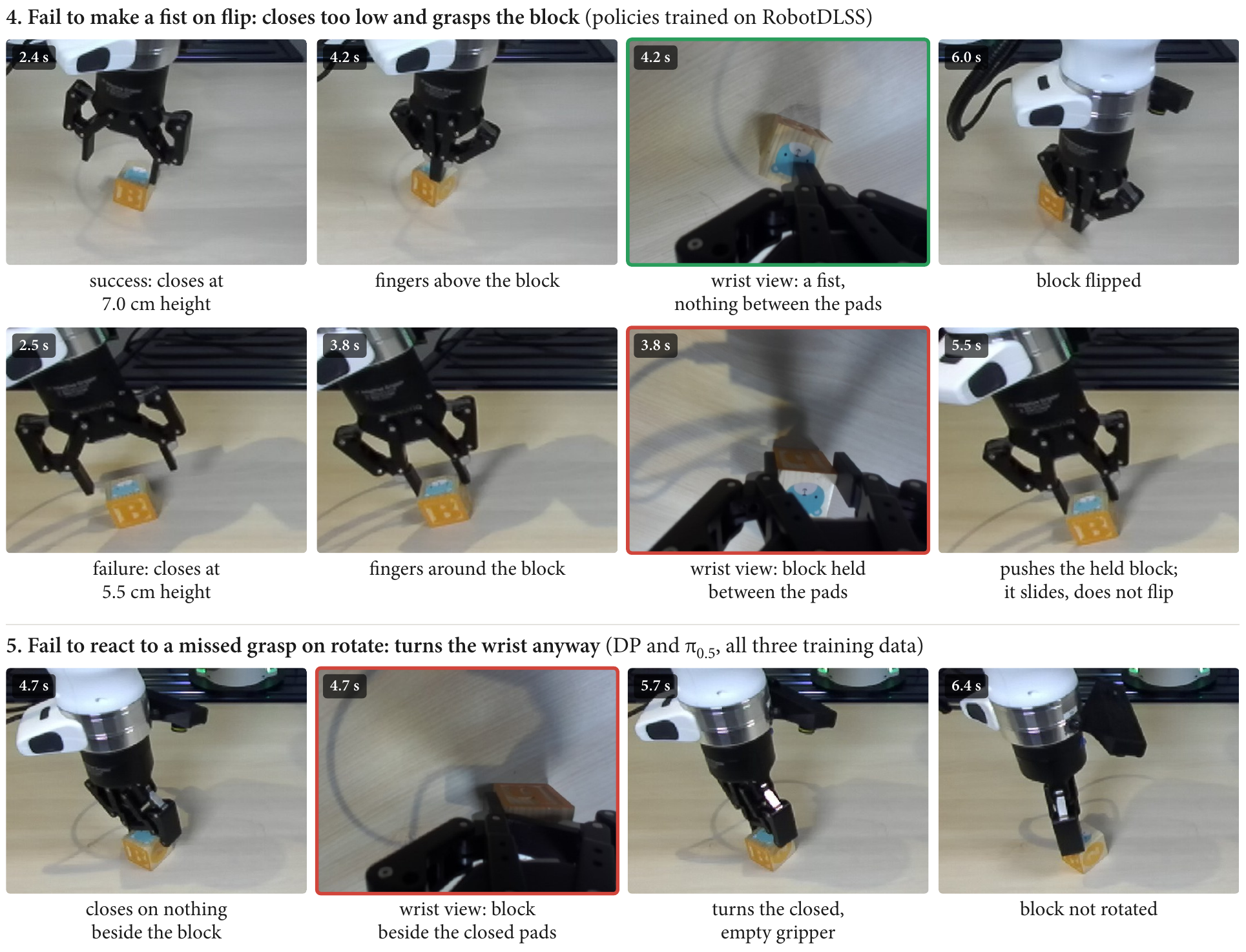}
\caption{\textbf{Real-robot failure patterns (4--5).} (4) Flip: closing too low grasps the block instead of pressing it
with a closed gripper. (5) Rotate: the wrist turns although the grasp missed.}
\label{fig:failures_b}
\end{figure*}

%% file: tab/molmobot_table.tex
\begin{table}[t]
\centering
\footnotesize
\setlength{\tabcolsep}{5pt}
\begin{tabular}{@{}lcc@{}}
\toprule
 & Simulator & RobotDLSS (Ours) \\
\midrule
\multicolumn{3}{@{}l}{\textit{Successes per object} \scriptsize(of 5 runs)} \\
Red cube & 4 & 5 \\
Yellow banana & 1 & 5 \\
Red apple & 4 & 3 \\
Orange clamp & 3 & 3 \\
Yellow lemon & 1 & 2 \\
Baseball & 1 & 1 \\
\midrule
Success & 14/30 (47\%) & \textbf{19/30 (63\%)} \\
Progress (\%) & 59 & \textbf{68} \\
Placed in the named bowl & 14/17 & \textbf{19/19} \\
\midrule
\multicolumn{3}{@{}l}{\textit{Failure causes} \scriptsize(runs)} \\
Target too far away & 5 & 6 \\
Unstable grasp & 6 & 5 \\
Same-color object in the bowl & 2 & 0 \\
Swinging between the bowls & 2 & 0 \\
Wrong bowl & 1 & 0 \\
\bottomrule
\end{tabular}
\caption{\textbf{MolmoBot pick-and-place on the real Franka FR3.} 30 paired runs per policy; the columns name the training images. Placed in the named bowl: out of the runs in which the object was carried.}
\label{tab:molmobot}
\end{table}

%% file: fig/fig_molmobot.tex
\begin{figure*}[t]
\centering
\includegraphics[width=\textwidth]{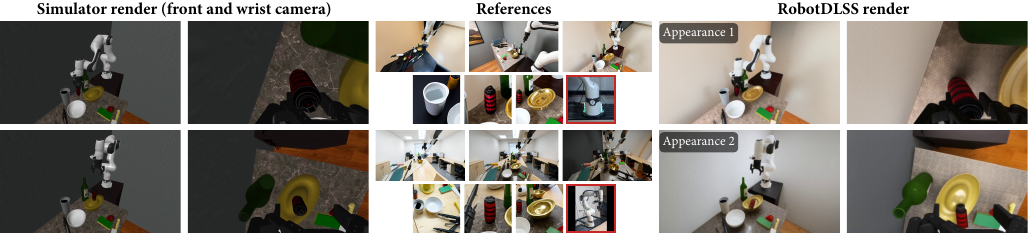}
\caption{\textbf{Training data of the MolmoBot experiment.} One simulated episode at two time steps (left), the references of its two appearances (middle), and the RobotDLSS renders (right). The scene and object references are generated from the first simulated frame by an image-editing model; the robot reference is a real photo (red border).}
\label{fig:molmobot_data}
\end{figure*}
\begin{figure*}[t]
\centering
\includegraphics[width=\textwidth]{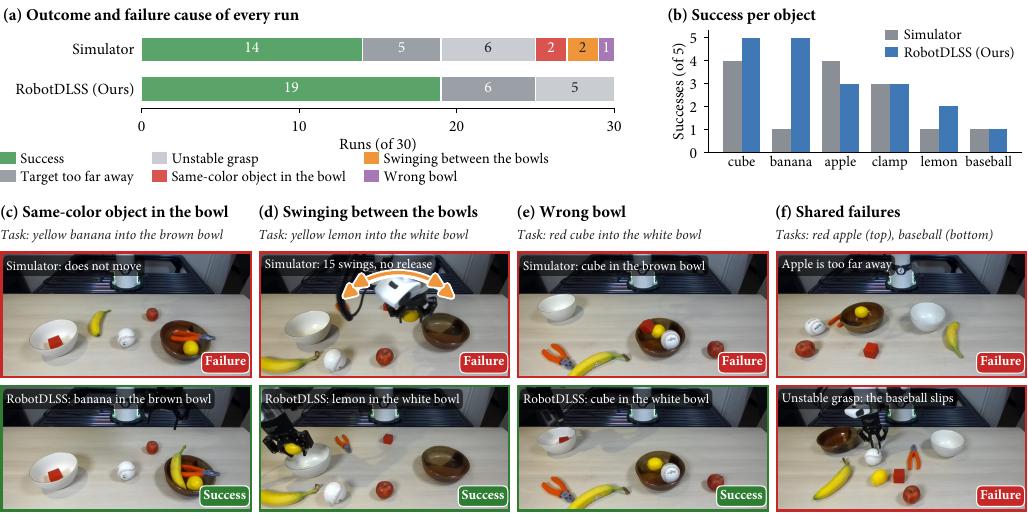}
\caption{\textbf{Failure analysis of MolmoBot pick-and-place.} Simulator and RobotDLSS name the training images of the two policies. (a) Outcome of the 30 runs per policy, with one primary cause per failure. (b) Successes per object. (c--e) The three decision errors of the policy trained on simulator renders (top) and the policy trained on RobotDLSS data on the same layout (bottom); in (d), the arrows mark the swinging of the held lemon between the two bowls. (f) The two failure causes shared by both policies.}
\label{fig:molmobot_failures}
\end{figure*}

%% file: tab/tab_abl_train.tex
\begin{table}[t]
\centering\footnotesize
\setlength{\tabcolsep}{3.3pt}
\renewcommand{\arraystretch}{1.1}
\begin{tabular}{@{}l ccccc@{}}
\toprule
Training recipe & \makecell{Real\\LPIPS$\downarrow$} & \makecell{\\FID$\downarrow$} & \makecell{Sim\\PSNR$\uparrow$} &
\makecell{XV\\PSNR$\uparrow$} & \makecell{Instance\\binding$\uparrow$} \\
\midrule
\input{tab/tab_abl_train_body.tex} 
\bottomrule
\end{tabular}
\caption{\textbf{Training ablations.} Every row is a model trained for 8{,}000 steps, and shows the change from the full recipe (top) when one component is removed. \textcolor{black!35}{Grey}: within noise; \catbox{cno!20}: clearly worse (darker is larger). LPIPS is $\times100$; XV: cross-view in-fill.}
\label{tab:abl_train}
\end{table}

%% file: tab/tab_abl_train_body.tex
\rowcolor{oursbg}
Full recipe & $23.76$ & $114.2$ & $25.04$ & $22.53$ & $81.2$ \\
\midrule
\textit{Noise floor} & \textcolor{black!55}{$-0.19$} & \textcolor{black!55}{$-3.8$} & \textcolor{black!55}{$+0.12$} & \textcolor{black!55}{$-0.06$} & \textcolor{black!55}{$-1.2$} \\
\midrule
w/o simulated pairs & \cellcolor{cno!17}$+2.81$ & \textcolor{black!35}{$-0.2$} & \cellcolor{cno!28}$-6.64$ & \cellcolor{cno!28}$-7.66$ & \cellcolor{cno!28}$-47.6$ \\
w/o real data & \cellcolor{cno!19}$+3.35$ & \cellcolor{cno!8}$+12.8$ & $+0.49$ & $+1.33$ & $+6.0$ \\
w/o sim-aug & \cellcolor{cno!9}$+0.93$ & $+6.9$ & $-0.26$ & \textcolor{black!35}{$-0.08$} & $-1.2$ \\
w/o joint recoloring & \cellcolor{cno!9}$+0.85$ & \textcolor{black!35}{$+0.4$} & \textcolor{black!35}{$+0.05$} & \textcolor{black!35}{$-0.17$} & \cellcolor{cno!19}$-22.0$ \\
\midrule
w/o instance score & \cellcolor{cno!9}$+0.84$ & $+5.8$ & $-0.08$ & \textcolor{black!35}{$-0.15$} & \cellcolor{cno!12}$-9.4$ \\
w/o ray score & $+0.39$ & $+4.6$ & $-0.25$ & \cellcolor{cno!9}$-1.01$ & \cellcolor{cno!14}$-13.2$ \\

%% file: tab/tab_abl_infer.tex
\begin{table}[t]
\centering\footnotesize
\setlength{\tabcolsep}{4.5pt}
\renewcommand{\arraystretch}{1.1}
\begin{tabular}{@{}l cccc@{}}
\toprule
Test-time change & \makecell{Real\\LPIPS$\downarrow$} & \makecell{Sim\\PSNR$\uparrow$} & \makecell{XV\\PSNR$\uparrow$} &
\makecell{\\$R_\mathrm{warp}$} \\
\midrule
\input{tab/tab_abl_infer_body.tex} 
\bottomrule
\end{tabular}
\caption{\textbf{Inference ablations.} Every row uses the fully trained model of \cref{tab:main} with the same weights, without retraining, and shows the change from the full model (top) when its inputs are changed at test time. Colors as in \cref{tab:abl_train}.}
\label{tab:abl_infer}
\end{table}

%% file: tab/tab_abl_infer_body.tex
\rowcolor{oursbg}
Full model ($K{=}8$) & $24.32$ & $28.25$ & $25.87$ & $0.86$ \\
\midrule
4 references & \cellcolor{cno!21}$+3.95$ & \cellcolor{cno!12}$-1.05$ & $-0.18$ & $+0.06$ \\
2 references & \cellcolor{cno!28}$+6.45$ & \cellcolor{cno!24}$-3.10$ & \cellcolor{cno!10}$-1.20$ & $+0.08$ \\
1 reference & \cellcolor{cno!28}$+9.21$ & \cellcolor{cno!28}$-5.13$ & \cellcolor{cno!14}$-2.52$ & \cellcolor{cno!9}$+0.13$ \\
No reference & \cellcolor{cno!28}$+13.98$ & \cellcolor{cno!28}$-13.68$ & \cellcolor{cno!28}$-11.62$ & \cellcolor{cno!8}$+0.11$ \\
Wrong-scene refs. & \cellcolor{cno!9}$+0.80$ & \cellcolor{cno!28}$-17.04$ & \cellcolor{cno!28}$-14.60$ & \cellcolor{cno!9}$+0.15$ \\
No temporal context & $+0.22$ & \textcolor{black!35}{$0.00$} & \textcolor{black!35}{$0.00$} & \cellcolor{cno!12}$+0.29$ \\